\RequirePackage{float}
\documentclass[pdflatex,sn-basic]{sn-jnl}

\usepackage{graphicx}%
\usepackage{multirow}%
\usepackage{amsmath,amssymb,amsfonts}%
\usepackage{amsthm}%
\usepackage[title]{appendix}%
\usepackage{xcolor}%
\usepackage{textcomp}%
\usepackage{manyfoot}%
\usepackage{booktabs}%
\usepackage{algorithm}%
\usepackage{algorithmicx}%
\usepackage{algpseudocode}%
\usepackage{listings}%
\usepackage{tabularx}%
\usepackage{refcount}%
\usepackage{array}%

\DeclareRobustCommand{\us}{\char95 }
\newcommand{\widetable}{\renewcommand{\tablebodyfont}{\normalfont\fontsize{10}{12.5}\selectfont}%
  \let\tablecaptionfont\tablebodyfont\let\tablefootnotefont\tablebodyfont\tablebodyfont}
\makeatletter
\newcommand{\turnpage}[1]{\ifdefined\pdfpageattr\global\pdfpageattr{#1}\fi}
\newcommand{\numberfoot}{\ifnum\value{page}=\getpagerefnumber{tab:2}\relax\turnpage{/Rotate 90}%
    \rlap{\kern\dimexpr\textwidth+\footskip\relax
      \raisebox{\dimexpr\footskip+71.6mm\relax}[0pt][0pt]{\rotatebox{90}{\hbox to0pt{\hss\thepage\hss}}}}\hfill
  \else\turnpage{}\hfill\thepage\hfill\fi}
\g@addto@macro\ps@headings{\let\@oddfoot\numberfoot\let\@evenfoot\numberfoot}
\makeatother

\setcitestyle{yysep={, }}
\begin{document}
\title[Geospatial observability for GeoAIOps]{Geospatial Observability for GeoAIOps: Integrating Time-Series Monitoring Infrastructure into Spatial Informatics}

\author*[1]{\fnm{Taiping} \sur{Liu}}\email{tliu25@gmu.edu}
\let\TaipingLiuEmail\corrauthemail
\let\corrauthemail\empty
\author[2]{\fnm{Kangyu} \sur{Liang}}\email{kliang5@gmu.edu}
\author[3]{\fnm{Yifei} \sur{Wang}}\email{ywang214@gmu.edu}
\author[1]{\fnm{Guiping} \sur{Hu}}\email{ghu4@gmu.edu}
\author[3]{\fnm{Ziheng} \sur{Sun}}\email{zsun@gmu.edu}
\author*[1]{\fnm{Lizhi} \sur{Wang}}\email{lwang51@gmu.edu}
\let\LizhiWangEmail\corrauthemail
\let\corrauthemail\empty
\renewcommand{\corrauthemail}{\LizhiWangEmail\TaipingLiuEmail}

\affil*[1]{\orgdiv{Department of Systems Engineering and Operations Research}, \orgname{George~Mason~University}, \orgaddress{\city{Fairfax},~\state{VA},~\country{USA}}}
\affil[2]{\orgdiv{Department of Civil, Environmental, and Infrastructure Engineering}, \orgname{George~Mason~University}, \orgaddress{\city{Fairfax},~\state{VA},~\country{USA}}}
\affil[3]{\orgdiv{Department of Geography and Geoinformation Science}, \orgname{George~Mason~University}, \orgaddress{\city{Fairfax},~\state{VA},~\country{USA}}}

\abstract{Geospatial artificial intelligence for operations (GeoAIOps) aims to detect, investigate and respond to events whose meaning depends on where they happen, such as smoke reaching a city or a ship entering a closed zone. What a monitor can later establish depends on where spatial aggregation happens and which evidence is kept. We define geospatial observability, the capacity to establish how spatial observations, reference data and executed evaluations produced a geographic decision, and build it into Prometheus, an open-source monitoring system. Spatial results enter its query engine as virtual series, so one rule can combine time-series, geometry and reference stores. The geometry store durably acknowledged 1.19 million positions per second, 2.72 times the rate of TimescaleDB with PostGIS, and a version-correct index cut 99th-percentile latency for moving-point queries from 627 to 9 ms. In a replay of June 2023 wildfire smoke over 48 US air-quality sites, rules combining readings, smoke polygons and satellite fire detections matched a separate reconstruction in all 25,200 alert states and 257 notifications. Across timing settings, the smoke alert started 24--43 times if one polygon could outlast the hold and at most seven otherwise. In a road-network replay, four retained evaluations verified all 920 alert transitions but dated only 8 of 451 episode onsets. In a harbour replay, native and exporter-based rules raised identical alerts. For a zone drawn afterwards, one native expression covered past and incoming positions, whereas an exporter supplied membership only from then on. A language-model agent gathered reproducible evidence on that zone.}

\keywords{Geospatial observability, GeoAIOps, Time-series monitoring, Spatio-temporal database, Alert verification, Wildfire smoke}

\maketitle

\section{Introduction}\label{sec:1}

In June 2023, smoke from wildfires in Canada drifted over the northeastern United States and degraded air quality across the region \citep{yu2024}. Which air-quality stations under the smoke exceeded their limits, and in which states? Asked once, this is a spatial query. Asked every hour, it becomes a monitoring problem, and a new choice appears. An alert can follow the state in which some station keeps exceeding its limit, or a particular station that keeps doing so, and the two rules can raise different alerts from exactly the same observations. Vessels entering port zones and congestion spreading across road districts pose the same problem: a decision evaluated again and again over geometry that keeps changing.

Information technology (IT) operations has mature infrastructure for the non-spatial version of this problem. Monitoring systems such as Prometheus, an open-source system that supervises servers and networks, store measurements as time series named by sets of labels and evaluate rules over them on a fixed clock. Recording rules save derived series. Alerting rules track every alert from pending through firing to resolved under a stable identity and notify the people who must respond \citep{prometheus2026a,prometheus2026b,prometheus2026c}. This infrastructure is the substrate on which artificial intelligence for IT operations (AIOps) detects, diagnoses and mitigates incidents \citep{chen2020,notaro2021}. Earth science platforms have begun to use it for their own software. A recent volcano-monitoring architecture, for example, collects metrics from its workers, message brokers and servers with Prometheus, while observations of the volcano travel through a separate messaging system \citep{cantiello2026}. Table~\ref{tab:1} lists the functions that such infrastructure provides and the geographic question that each one raises when the monitored process is spatial.

\begin{table}[!t]
\centering
\caption{Operational monitoring functions and the geographic questions they raise}\label{tab:1}
\begin{tabularx}{\linewidth}{@{}>{\raggedright\arraybackslash}X>{\raggedright\arraybackslash}X>{\raggedright\arraybackslash}X@{}}
\toprule
\textbf{Operational function} & \textbf{Geographic design question} & \textbf{Implementation choice} \\
\midrule
Store observations & Can one value hold a complete scan, line or polygon? & Commit whole geometric observations in log order \\
\addlinespace[2.5pt]
Identify a monitored entity & Does a series follow an object, a scan or a region? & Separate source identity from the reporting key \\
\addlinespace[2.5pt]
Relate observations & Which location, support and reference edition apply? & Bind geometry and keyed attributes at evaluation \\
\addlinespace[2.5pt]
Evaluate a condition & Do the same objects satisfy all predicates? & Match by object before aggregating where required \\
\addlinespace[2.5pt]
Maintain an incident & Which entity must persist across evaluations? & Place the hold before or after grouping by geography \\
\addlinespace[2.5pt]
Investigate a transition & What was visible, evaluated and delivered? & Combine versions, recorded results, evaluation times and receipts \\
\bottomrule
\end{tabularx}
\footnotetext{Operational functions carry over from IT monitoring unchanged. The middle column lists the choices that a geographic application must make explicit, and the right column how this study treats each.}
\end{table}

Spatial informatics has parts of this infrastructure. Real-time geographic information system (GIS) platforms, for example, open and close incidents on spatial conditions \citep{esri2026a}. Spatial databases and stream processors compute time-varying relations \citep{guting2000,shaikh2022} but provide no alert lifecycle, and the time-series databases behind monitoring systems typically store numbers rather than geometries \citep{pelkonen2015}. The challenge is to integrate spatial observations and numerical time series within a single monitoring rule while preserving the alert lifecycle and the evidence needed to verify its decisions. A common bridge is an exporter, a small service that runs spatial tests in an external database and exposes their results for the monitor to collect. The monitor then holds only the indicators chosen in advance, and an exporter that reports regional counts alone also discards the object identities that a later rule or investigation may need. A series of counts per state tells an analyst that at least one station qualified at every evaluation. In general it cannot tell whether any single station qualified throughout.

This paper therefore asks one scientific question: When spatial observations enter continuous monitoring, at which point may a rule aggregate them, and which records must be kept, so that a geographic alert can be verified afterwards? Section~\ref{sec:3} answers it with a formal model. The system in Section~\ref{sec:4} implements the answer, and the replays in Section~\ref{sec:5} test it.

Building such a system means solving four problems at once. The rule language must let an author choose where object identities are discarded, because this point decides what can later be proved. Rules must compose spatial and numerical operations in both directions, for example ranking observations by a measurement and then recovering their positions, without losing object identity. Complete geometries, from vehicle positions to satellite scans and polygons with holes, must be ingested durably at monitoring rates. Finally, indexes must accelerate selective spatial queries without changing which version of an observation a rule sees.

\begin{figure}[!t]
\hypersetup{pdfview=Fit}
\centering
\includegraphics[width=\textwidth]{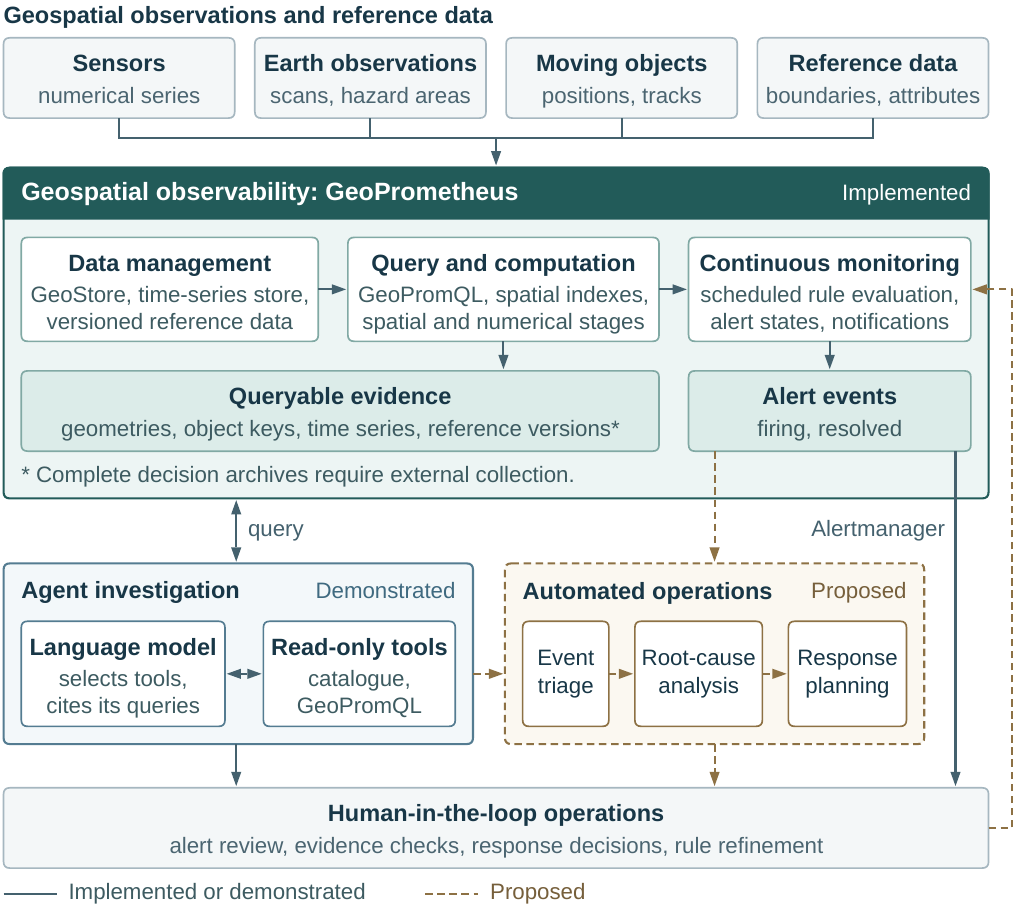}
\caption{Overview of geospatial artificial intelligence for operations (GeoAIOps) and the status of its parts in this paper. GeoPrometheus is the monitoring server described here. It keeps geometries in GeoStore and measurements in a time-series store, evaluates expressions written in GeoPromQL, its query language, and runs rules on a fixed clock. This yields evidence that can be queried later and alert events that Alertmanager delivers. In the demonstration of Section~\ref{sec:6.3}, a language model queried the evidence through two read-only tools. Event triage, root-cause analysis and response planning are proposed and lie outside this paper. People review alerts and answers, decide on responses and refine rules. The asterisk marks records that a deployment must complete itself (Section~\ref{sec:4.6})}\label{fig:1}
\end{figure}

\begin{figure}[!t]
\hypersetup{pdfview=Fit}
\centering
\includegraphics[width=\textwidth]{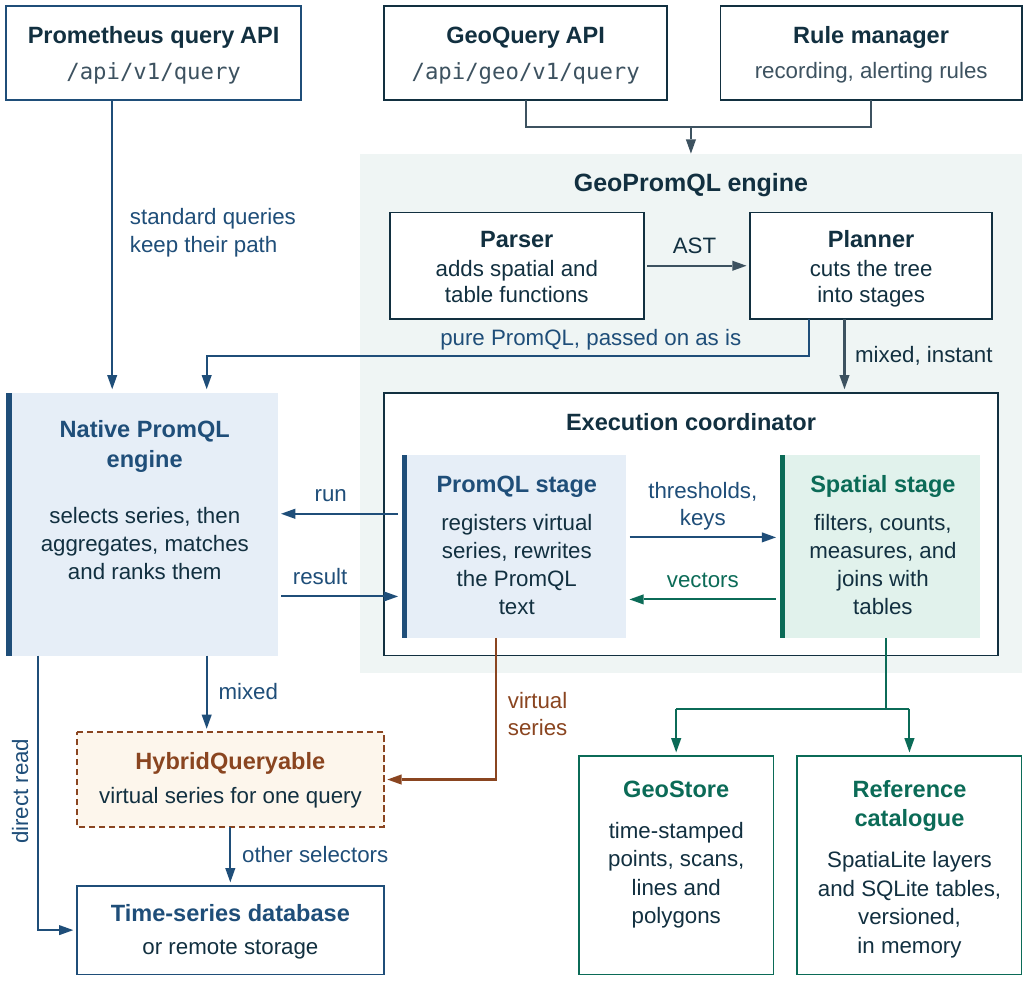}
\caption{How queries and rules reach several stores in GeoPrometheus. Arrows show the path of a query and of the values exchanged. Queries sent to the Prometheus query interface go straight to the native engine for the Prometheus Query Language (PromQL). GeoQuery requests and rules enter the GeoPromQL engine, where the parser builds an abstract syntax tree (AST) and the planner cuts it into stages. Expressions without a spatial part are passed on unchanged. For a mixed expression, the execution coordinator runs each PromQL stage in the native engine and each spatial stage against GeoStore and the reference catalogue. PromQL stages hand thresholds and keys to spatial stages and receive labelled vectors. The native engine reads mixed expressions through HybridQueryable, which serves those vectors as virtual series and forwards all other selectors to the time-series database or remote storage. A dashed outline marks the virtual storage}\label{fig:2}
\end{figure}

We call the broader goal geospatial artificial intelligence for operations (GeoAIOps): detecting, investigating and responding to events whose meaning depends on where they happen, with the monitoring machinery on which AIOps relies. This paper builds its foundation. Figure~\ref{fig:1} gives an overview. We implement the monitoring system, which raises alerts and keeps the evidence behind them open to queries, and we demonstrate an agent that uses this evidence. Automated triage, root-cause analysis and response planning are proposed for later work. We address the four problems through geospatial observability, the capacity of a monitoring system to establish how spatial observations, reference data and the executed sequence of evaluations produced a geographic decision, and through a system that realises it inside the Prometheus server (Fig.~\ref{fig:2}). The paper makes four contributions.

\textbf{C1. Native multisource integration.} We integrate time-stamped geometries, static spatial layers, keyed attribute tables and numerical series into the rule evaluator of an established monitoring server. The extension controls the point where a query enters, sends each part of an expression to the store that holds its data and returns the results to the native query engine as virtual series. It changes only five existing production source files, and spatial rules inherit the host's scheduling, recording rules, alert lifecycle and notifications. Because rules evaluate spatial expressions over retained geometry, a historical query and a monitoring rule can apply the same spatial test to a reference added after deployment (Sections \ref{sec:4.1}, \ref{sec:4.3}, \ref{sec:4.4} and \ref{sec:5.5}).

\textbf{C2. A geometry-native time-series store.} GeoStore commits complete point, scan, line and polygon observations through a pipeline that builds write-ahead log pages and queryable in-memory parts in parallel and publishes them in log order, with a durable and an in-memory mode and version-correct spatial indexes. With 500 concurrent writers and synchronous durability, it acknowledged 1.19 million positions per second, 2.72 times the rate of TimescaleDB with PostGIS. An index over current positions reduced 99th-percentile latency for moving-point queries from 627 to 9 ms (Sections \ref{sec:4.2}, \ref{sec:4.5} and \ref{sec:5.2}).

\textbf{C3. A typed compiler for bidirectional spatial--numerical rules.} We extend the abstract syntax tree of the Prometheus Query Language (PromQL) with geometry and table types and partition each expression into spatial operators and native stages. The stages exchange scalars, labelled values and object keys in both directions, share spatial work and preserve the result of the unpartitioned expression (Section~\ref{sec:4.4}).

\textbf{C4. A method for verifiable spatial rules.} We derive which aggregation orders discard decisive identities, how long an observation must stay valid to carry an alert, how much execution history verifies a transition or the onset of an episode, and when a retained record suffices for a claim. Replays show that these choices change both the alerts raised and what can be verified afterwards (Sections \ref{sec:3} and \ref{sec:5.4}).

Together, the contributions lay the observational foundation for GeoAIOps, in which automated agents investigate geographic incidents from verifiable evidence. Section~\ref{sec:2} reviews related work. Section~\ref{sec:3} (the model) and Section~\ref{sec:4} (the system) form the methods of the study. Section~\ref{sec:5} reports results for five research questions, Section~\ref{sec:6} discusses implications for hazard and environmental monitoring and gives a first demonstration with a language-model agent, and Section~\ref{sec:7} concludes.

\section{Related work}\label{sec:2}

\subsection{Continuous spatial queries and moving objects}\label{sec:2.1}

Spatial databases have long treated change as a first-class concern. Moving-object data types give trajectories a formal algebra \citep{guting2000}, and continuous query processors such as SINA maintain spatio-temporal answers incrementally as objects move \citep{mokbel2004}. Later processors bound the cost of monitoring nearest neighbours by restricting work to the region around each query \citep{mouratidis2005,xiong2005}. They keep current locations and query state rather than a history, so a later question cannot be evaluated over geometry already passed. Stream systems carry these ideas into distributed settings. GeoFlink evaluates range, nearest-neighbour and join queries over streams of points, lines and polygons \citep{shaikh2022}. GeoMesa scales spatio-temporal storage across clusters \citep{hughes2015}, and TrajMesa manages whole trajectories in a distributed store \citep{lir2023}. MobilityDB brings temporal geometries into PostgreSQL, where it supports road-network traffic analysis \citep{sakr2023}.

These systems compute time-varying spatial relations, but they stop short of the operational layer that turns a relation into a monitored state. Monitoring needs a rule scheduled on a fixed clock, an alert whose identity persists across evaluations, a lifecycle from pending through firing to resolution and a path that delivers notifications. An ordinary database query answers once, whereas a monitoring rule must re-establish its answer at every evaluation and compare it with the previous one.

\subsection{Time-series monitoring and storage}\label{sec:2.2}

Operational monitoring rests on time-series databases built for numerical samples. Gorilla compresses floating-point series in memory to serve monitoring queries at scale \citep{pelkonen2015}. Prometheus couples a local time-series store with a rule evaluator, and every label set that an alerting rule returns carries its own alert state \citep{prometheus2026a}. Durable ingestion follows database practice. A write-ahead log makes acknowledged writes recoverable \citep{mohan1992}, and log-structured merging turns scattered writes into sequential ones \citep{oneil1996}.

Geographic observations fit this model poorly. A sample is usually one number under a label set, whereas a geographic observation can be a satellite scan carrying thousands of attributed detections or a multipart polygon with holes whose vertex count changes at every report. InfluxDB's Flux geo package represents points as latitude and longitude fields indexed by S2 cell tags \citep{influxdata2026e}. It can filter points by region, but it documents no type for a line or polygon observation. Monitoring geographic processes therefore needs a store whose atomic unit is a complete geometric observation.

\subsection{Events, identity and aggregation in GIScience}\label{sec:2.3}

Geographic information science (GIScience) distinguishes the objects that persist through time from the events and observations that describe them \citep{hornsby2000,worboys2005}. Temporal GIS represent change through snapshots, space--time composites and frameworks that relate what, where and when \citep{langran1992,peuquet1994}. These models record how the world changed and do not cover the decisions that a rule took at each evaluation. The Observations, Measurements and Samples standard relates each observation to a feature of interest, an observed property and a procedure \citep{open2023}. The SensorThings API standardises how such observations are described and served \citep{open2021}, and Sensor Web Enablement adds services for tasking sensors and publishing events \citep{broring2011}. These standards define how observations reach an application. How the decisions that a rule takes over them are retained and checked is outside their scope. Geosensor network research applied these ideas to monitoring and modelled how qualitative changes of regions can be inferred from distributed readings \citep{worboys2006}. Spatio-temporal logics specify monitored properties of spatial signals, including spatial aggregation \citep{nenzi2018,ma2020}. Composite event recognition combines vessel reports, spatial relations and temporal conditions in maritime surveillance \citep{pitsikalis2019}, and real-time GIS analytics maintain incidents with opening and closing conditions \citep{esri2026a}.

Earth science informatics has built such systems for hazards and the environment. Sensor webs were coupled with grid computing for flood monitoring \citep{kussul2009}. The O2A framework carries observations from instruments through near-real-time monitoring to archives \citep{koppe2026}, and message-passing workers analyse volcano data in real time \citep{cantiello2026}. An on-site earthquake early warning system turns strong-motion readings into alarms \citep{kafadar2024}. These systems are built to deliver observations, results and alarms quickly. We address the step that follows, when an alarm has to be verified.

Complex event processing detects composite patterns over streams with windows and sequence operators \citep{cugola2012}. It is built to report what was detected, rather than to confirm a detection later or to test retained geometry against a zone drawn afterwards.

A second strand of GIScience concerns aggregation. The modifiable areal unit problem shows that results depend on the zoning and scale of the reporting units \citep{fotheringham1991}, and the ecological fallacy shows that relations among aggregates need not hold for the individuals inside them \citep{robinson1950}. The modifiable temporal unit problem extends the first to time: space--time clusters change with the length and origin of the temporal unit \citep{cheng2014}. Warning practice meets these problems when it converts the footprint of a forecast hazard into administrative units that recipients recognise \citep{lendholt2011}, because the conversion aggregates before the warning is issued. Continuous monitoring adds the record of evaluations to them. Once two different contributor histories have produced the same sequence of regional counts, no temporal operator that reads those counts can tell them apart. Section~\ref{sec:3} turns this observation into a rule for designing continuous spatial monitors.

\subsection{Observability, provenance and verification}\label{sec:2.4}

In control theory a system is observable when its internal state can be inferred from its outputs \citep{kalman1960}. Software engineering adopted the term for the capacity to explain a running system's behaviour from its metrics, logs and traces \citep{niedermaier2019}. Provenance research asks how a result was derived. Geospatial lineage links products to their sources and processing steps \citep{closa2019}, provenance tracking records how Earth science datasets were produced while instruments and processing systems change \citep{tilmes2010}, streaming provenance traces an output to individual input records \citep{palyvos-giannas2019} and NEXUS connects spatio-temporal reasoning with explanation in geospatial intelligence \citep{duckham2022}. Whether the records of a monitor suffice to verify a claim is a different question, and database theory supplies a precise criterion for it: a view determines a query when every pair of databases that agree on the view also agree on the query \citep{nash2010}. We apply this criterion to execution histories, so that it states which monitoring records determine which geographic claims.

\subsection{From AIOps to geospatial monitoring}\label{sec:2.5}

AIOps automates the incident lifecycle of online services, from detection and triage to diagnosis and mitigation \citep{chen2020,notaro2021}. AIOpsLab now evaluates autonomous agents on these tasks in cloud environments \citep{chen2025}. Much of this work relies on a monitoring substrate of reliable series, scheduled rules and alert records. GeoAI \citep{janowicz2020} and autonomous GIS \citep{li2023} bring artificial intelligence into geographic analysis. In the opposite direction, IBM's External Risks Observer places environmental hazards on an IT service topology and tests their proximity to infrastructure \citep{kemish2025}. We bring the monitoring substrate of IT operations into spatial informatics, so that the geographic process itself becomes the monitored system.

Table~\ref{tab:2} compares the documented capabilities of representative alternatives. A spatial database with an exporter, an alerting service that queries such a database, a spatial stream processor, a time-series language with a geographic package and a real-time GIS platform each provide part of what continuous spatial monitoring needs. Kibana also has a rule that alerts when a tracked entity enters or leaves a boundary \citep{elastic2026}. None of them documents a single expression that passes spatial results to time-series operators and returns the selected keys to the original observations while a persistent alert follows the result. Zeros and nulls can be told apart in other systems. In ArcGIS Velocity, for example, a feature without a match can receive a zero count and null statistics \citep{esri2026c}. None documents coverage-aware zero emission, in which a count of zero is returned only for a region that the observations declare they cover (Section~\ref{sec:3.3}), or a way to report the reference version behind a result.

\begin{sidewaystable}[p]
\hypersetup{pdfview=Fit}\widetable
\hspace*{-51mm}\begin{minipage}{244mm}
\caption{Documented capabilities of alternative approaches to continuous spatial monitoring}\label{tab:2}
\begin{tabularx}{\linewidth}{@{}>{\raggedright\arraybackslash}p{3.7cm}>{\raggedright\arraybackslash}X>{\raggedright\arraybackslash}X>{\raggedright\arraybackslash}X>{\raggedright\arraybackslash}X>{\raggedright\arraybackslash}X>{\raggedright\arraybackslash}X@{}}
\toprule
\textbf{Capability} & \textbf{Spatial database with exporter} & \textbf{Grafana Alerting with PostGIS} & \textbf{GeoFlink} & \textbf{InfluxDB Flux Geo\textsuperscript{a}} & \textbf{ArcGIS Velocity} & \textbf{This study} \\
\midrule
Time-varying geometry types & Any type as stored rows\textsuperscript{b} & Any type as stored rows & Points, lines, polygons and their multipart forms & Points & Points, multipoints, lines and polygons & Points, lines, polygons and their multipart forms \\
\addlinespace[4pt]
Reference layers and keyed tables & SQL joins & SQL joins & Query geometries or a second stream & Keyed tables by join; regions as literals & Reloadable data sources and joins & Versioned catalogue bound per request \\
\addlinespace[4pt]
Continuous evaluation & Scrape of the exporter & Scheduled queries & Per record or per window & Checks and Flux tasks & Real-time or scheduled analytics & Scheduled rule evaluation \\
\addlinespace[4pt]
Monitor series as input to a spatial step & Only if the exporter queries the monitor & Sources combined by expressions on query results & --- & Within one script & --- & Within one expression \\
\addlinespace[4pt]
Ranked keys return to the original observations & Within SQL, before export & Within SQL & Nearest objects, ranked by distance & Possible by join & --- & Within one expression \\
\addlinespace[4pt]
Persistent alert identity and lifecycle & Provided by the external monitor & One alert instance per label set & --- & Status levels and state changes & Incident identifier and status & Provided by the host alert rules \\
\addlinespace[4pt]
Coverage-aware zero emission & --- & --- & --- & --- & --- & Zero only where coverage is declared (Equation~\ref{eq:3}) \\
\addlinespace[4pt]
Reference version identified with a result & --- & --- & --- & --- & --- & Response header for interactive queries \\
\bottomrule
\end{tabularx}
\footnotetext{Capabilities are as described in each system's official documentation or publication: MobilityDB as a representative temporal spatial database \citep{mobilitydb2026}, Grafana \citep{grafana2026a,grafana2026b}, GeoFlink \citep{shaikh2022}, InfluxDB \citep{influxdata2026b,influxdata2026c,influxdata2026d,influxdata2026e} and ArcGIS Velocity \citep{esri2026a,esri2026b,esri2026c,esri2026d}. A dash means not described.}
\footnotetext{\textsuperscript{a}~Flux is in maintenance mode and is not supported in InfluxDB 3 \citep{influxdata2026a}.}
\footnotetext{\textsuperscript{b}~MobilityDB has provided temporal types for arbitrary geometries since version 1.3, with discrete or stepwise interpolation.}
\par\vspace{14pt}
\end{minipage}
\end{sidewaystable}

On the GIS side, ArcGIS Velocity is the closest to our setting, because it combines real-time spatial analysis with incidents that have an identifier and a status \citep{esri2026a}. Our focus differs: we evaluate spatial and monitoring data within one rule and ask how its alerts can be verified afterwards.

\section{Geospatial observability}\label{sec:3}

A monitoring rule turns observations into a decision at every evaluation. When the observations are geographic, the rule must also settle four points that a numerical monitor usually leaves implicit: the object that an observation describes, the geometry that a predicate tests, the version of the data that an evaluation sees and the unit that an alert follows. This section formalises these choices and derives from them the records a rule must keep for its alerts to remain verifiable. The results become the requirements for the system in Section~\ref{sec:4}.

We define \emph{geospatial observability} as the capacity of a monitoring system to establish how spatial observations, reference data and the executed sequence of evaluations produced a geographic decision. The definition follows control theory, where a state variable is observable if the outputs measured over a finite interval determine its value \citep{kalman1960}. Here the variable is the truth of a geographic claim, such as ``this vehicle stayed in the district for three evaluations'', and the outputs are the records the system retains. Observability is therefore relative to a claim. A system can determine a district's alert history exactly while saying nothing about any individual vehicle.

\subsection{Four roles in a spatial rule}\label{sec:3.1}

Consider a network of air-quality stations. An analyst wants to monitor the US states where a station's reading exceeds its limit while smoke reaches the area around the station. The station key joins each reading to its limit and location. The area around the station defines where the spatial test applies. A reference layer assigns each station to one or more reporting regions. An alert can then follow the station, the region or the pair, and nothing in the input data decides which.

We therefore distinguish four roles. An \emph{observation} is a time-stamped value, possibly a complete geometry with attributes, such as a vehicle position, a satellite scan of fire detections or a smoke polygon. An \emph{object key} establishes that records from different sources describe the same entity. \emph{Spatial support} is the geometry over which a predicate is evaluated, such as a window around a station. A \emph{reporting key} identifies the unit that a later aggregation or stateful rule follows.

The roles can coincide, but each can vary independently of the others. For example, a moving vehicle keeps its key while changing location, a fixed sensor can be tested with windows of different sizes, and several regions can cover the same point. Because a stateful rule follows the labels it receives, grouping observations by region is a geographical decision even when no coordinate survives in the resulting series. It is the monitoring counterpart of the modifiable areal unit problem.

\subsection{Time, visibility and reference version}\label{sec:3.2}

Let a spatial observation have series identity $s_i$, observation time $\tau_i$, geometry $g_i$, attributes $a_i$ and commit sequence $c_i$. The geometry carries its type and coordinate reference system. An evaluation at time $T$ sees a committed prefix ending at sequence $L$ and selects, for series $s$, the observation with index
\begin{equation}\label{eq:1}
i_s^*(T,L)=\underset{i:\,s_i=s,\ \tau_i\le T,\ c_i\le L}{\operatorname{arg\,max}}\ \tau_i .
\end{equation}

The selection is undefined if no observation qualifies. A series holds at most one value per observation time. A complete multipoint scan is one such value. Its members carry their own attributes, their number can change between scans, and a member's position in one scan says nothing about the next scan unless an identifier links them.

Freshness and spatial eligibility apply to the selected observation, not to the history. Suppose a vehicle reports a position inside a polygon and then one outside it, both within the permitted age. Selecting the latest report and then testing membership gives a negative result. Searching for the latest report inside the polygon gives a positive one. Only the first matches the intent of a monitor, so an index that skips the newer observation must still let it suppress the older one.

The evaluation also binds a version of the reference data. The catalogue determines which features, attributes and grouping keys exist, and a query about yesterday can use today's boundaries. A late report can likewise become visible to a new query about yesterday. The evaluation timestamp therefore does not identify the data that were used, and reproducing a historical decision requires the original observation selections and the reference version.

\subsection{Zero, absence and coverage}\label{sec:3.3}

For a reporting key $r$, let $P_r$ be the non-empty set of selected polygons bearing that key, let $M$ be the multiset of eligible point members and let $x_u$ be the location of member $u$. With a boundary-inclusive covering predicate, the observed group count is
\begin{equation}\label{eq:2}
N_r=\sum_{u\in M}\mathbf{1}\{\exists p\in P_r:\ \operatorname{covers}(p,x_u)\}.
\end{equation}

The existential test sits inside the sum. A member covered by several polygons with the same key counts once, whereas polygons with different keys each count it, so group counts need not add up to the number of members.

A count of zero needs evidence as well. Let $C$ contain the features that the selected fresh observations declare they cover. The emitted value is
\begin{equation}\label{eq:3}
Y_r=\begin{cases}
N_r & \text{if }N_r>0,\\
0 & \text{if }N_r=0\ \text{and}\ P_r\subseteq C,\\
\bot & \text{otherwise},
\end{cases}
\end{equation}
where $\bot$ denotes an absent sample. We call this coverage-aware zero emission. When no member is counted, a region that the fresh observations declare covered receives a zero. A region left uncovered, because a source has expired, a report is missing or coverage is partial, receives no sample. A rule can therefore tell ``no detections'' apart from ``no evidence''. A positive count needs no coverage declaration, but under partial coverage it is only a lower bound. A rule that requires complete reporting checks the expected roster of sources separately.

Lines and polygons are tested as complete geometries. The evaluator compares envelopes first and then checks crossings, contacts and containment, respecting holes and the separation of multipart components. A line can cross a polygon with both endpoints outside it, and a polygon inside a hole does not intersect the surrounding polygon. Replacing either operand by a centroid or an envelope would change the answer. Three outcomes stay distinct: two available, disjoint operands return zero, an unavailable dynamic operand returns no sample, and an invalid reference such as an incompatible coordinate system raises an error.

\subsection{When may a rule discard object identity?}\label{sec:3.4}

Suppose $H$ is the set of reporting objects that meet a numerical condition, $B$ the set covered by a spatial footprint and $J=H\cap B$ the set meeting both, all for the same reporting unit and evaluation. Whether at least one object satisfies both conditions depends on how the two sets correspond, and two regional totals do not record that correspondence. This is the ecological fallacy in monitoring form: aggregates constrain the relations among individuals without determining them \citep{robinson1950}.

The constraint has an exact form. Take $k$ subsets $A_i$ of a common population of $n$ distinct objects with known sizes $a_i$. The classical Fr{\'{e}}chet bounds on a cell given marginal totals \citep{dobra2000} limit the size $z$ of their intersection to
\begin{equation}\label{eq:4}
\max\!\left(0,\sum_{i=1}^k a_i-(k-1)n\right)\ \leq\ z\ \leq\ \min_{1\leq i\leq k}a_i .
\end{equation}

Nesting the sets attains the upper bound. Spreading their complements over as many members as possible attains the lower bound. Both constructions assume that identities can be reassigned freely subject to the counts, so known trajectories or fixed spatial relationships can narrow the range.

\begin{figure}[!t]
\hypersetup{pdfview=Fit}
\centering
\includegraphics[width=\textwidth]{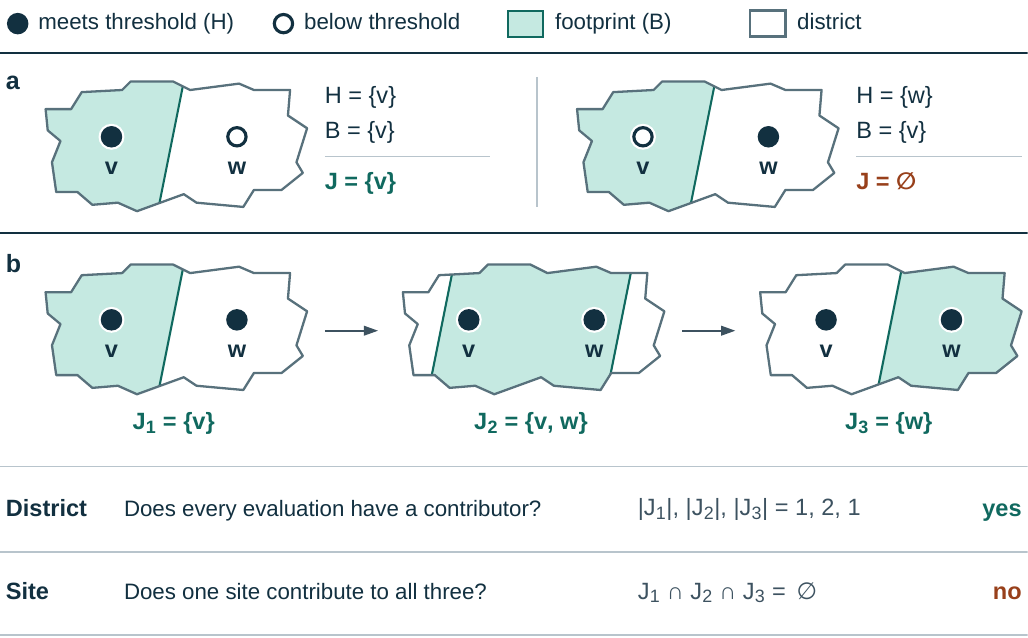}
\caption{How the order of matching, grouping and temporal testing changes a spatial rule. These schematic examples use two sites, $v$ and $w$, in a single district. Filled circles denote sites meeting the numerical threshold, which form the set $H$, and open circles sites below it. Shading denotes the footprint, whose covered sites form the set $B$, and $J$ is the intersection of $H$ and $B$. \textbf{a}~Exchanging the readings preserves both counts, $|H| = |B| = 1$, but changes the intersection. \textbf{b}~Both sites meet the threshold throughout. The footprint moves, so every evaluation has a contributor ($J_1$ to $J_3$) but no site is common to all three}\label{fig:3}
\end{figure}

A decision that at least $q$ objects satisfy every condition is therefore determined by the counts only if the lower bound reaches $q$ or the upper bound falls below it. Otherwise the same counts admit opposite decisions. Figure~\ref{fig:3}a shows the smallest case. One of two sites exceeds its threshold and the footprint covers one site, which is consistent with one match or with none.

The bound applies twice in rule design. Across sources, each set holds the objects that meet one condition at one instant. Across time, each set holds the contributors at one evaluation. If each scan counts distinct objects from the same known population, a positive lower bound in Equation~\ref{eq:4} guarantees at least one contributor common to all evaluations. The counts do not say which one it is. When the counts leave a decision open, the rule must match objects before it aggregates.

\subsection{Persistence and transitions}\label{sec:3.5}

Let $J_t$ be the confirmed contributors for a fixed region at evaluation $t$, with stable object identifiers and all required conditions applied. While evaluations run on schedule, a condition that must hold for a given time has to be met at a fixed number $m$ of consecutive evaluations, and the regional and object-level decisions are
\begin{equation}\label{eq:5}
F_t^{\mathrm{region}}=\prod_{j=0}^{m-1}\mathbf{1}\{|J_{t-j}|>0\},
\qquad
F_t^{\mathrm{object}}=\mathbf{1}\!\left\{\left|\bigcap_{j=0}^{m-1} J_{t-j}\right|>0\right\}.
\end{equation}

A common object implies uninterrupted regional support, but the converse fails. In Fig.~\ref{fig:3}b the contributing sets are $\{v\}$, $\{v,w\}$ and $\{w\}$. The region qualifies at all three evaluations while no single site does. Replacing the final set by $\{v\}$ preserves every count and reverses the object-level decision.

The two decisions need opposite orders of operation. For the regional condition, a rule can aggregate by region and then apply a hold. For the object condition, it must first establish continuity under the object key, keeping the region whenever objects can move between regions, and only then count persistent objects. The order also fixes what a verifier needs. Object identities can be discarded after the common-object test only if no later claim concerns individual objects.

Equation~\ref{eq:5} counts evaluations. Prometheus instead measures the hold in elapsed time, starting from the first evaluation that met the condition \citep{prometheus2026a}. The two are guaranteed to agree only while no evaluation is missed, so we state the timing rule first. Let $T_t$ be the timestamp of evaluation $t$, and let $b_t$ be one if the rule returns the alert's label set at that evaluation and zero otherwise. When $b_t=1$, let $S_t$ be the timestamp of the first evaluation in the unbroken run of positive results that ends at $t$. With a hold of length $D$, the alert is firing at evaluation $t$ exactly when
\begin{equation}\label{eq:6}
F_t=\mathbf{1}\{b_t=1\ \text{and}\ T_t-S_t\ge D\}.
\end{equation}

Equation~\ref{eq:6} holds for any spacing of evaluations. It assumes a fixed label set, an inactive initial state and resolution at the first evaluation that no longer returns the label set, which is the default behaviour of Prometheus.

When evaluations are equally spaced at an interval $\delta$ and none is skipped, the alert fires at the $m$th consecutive positive result, where $m=\lceil D/\delta\rceil+1$. Its changes of state then follow from $m+1$ results:
\begin{equation}\label{eq:7}
\Delta_t=F_t-F_{t-1}=(b_t-b_{t-m})\prod_{j=1}^{m-1} b_{t-j}.
\end{equation}

A positive value marks firing and a negative value marks resolution. Either transition requires the middle product to equal one, and the two endpoints set the direction, so $m+1$ consecutive results always suffice. They are also necessary in the worst case. When the last $m$ results are all positive, only the preceding one distinguishes a new start from continued firing.

A skipped evaluation breaks Equation~\ref{eq:7} but not Equation~\ref{eq:6}. The skipped time still counts towards the hold, so an alert can fire after fewer than $m$ positive results, and nothing records whether the condition lapsed in between. Because Prometheus resumes at a later tick of the same clock, skips only widen the spacing. The last $m+1$ executed evaluations therefore still determine every transition, provided that the verifier knows their timestamps and applies Equation~\ref{eq:6}. An evaluation whose query fails leaves the alert state unchanged and counts as skipped.

One observation can sustain an alert for the entire hold if it stays usable long enough. Suppose an observation made at $\tau$ becomes available after a delay $d$ and has validity $V$. If it expires at $\tau+V$, as in the smoke replay, it can support evaluations from $\tau+d$ up to but excluding $\tau+V$. Two evaluations in this interval can be $D$ apart only if $V-d>D$. If the rule includes the expiry instant, as GeoStore does for its maximum age, $V-d=D$ also suffices when evaluations fall on both endpoints and the condition holds throughout.

Verifying when an episode began is a different problem. A run of positive results can be arbitrarily long, so a verifier working from raw conditions must trace it back to its preceding break, a known reset or a trusted state record, and a gap in the archive can hide that break.

\subsection{Sufficient evidence and a design procedure}\label{sec:3.6}

We can now state when a record supports a claim. Let $E$ be an admissible execution history: the source values and versions visible to each evaluation, the rule and its initial state, the evaluations that actually ran and any delivery records. A retained record $\pi(E)$ is a projection of that history. A claim $q(E)$ may concern a spatial predicate, the onset of an episode or the receipt of a notification. The record is \emph{sufficient} for the claim if
\begin{equation}\label{eq:8}
\pi(E)=\pi(E')\quad\Longrightarrow\quad q(E)=q(E')\qquad\text{for all admissible }E,E'.
\end{equation}

Equation~\ref{eq:8} is view determinacy \citep{nash2010} applied to executions, and it makes geospatial observability testable. A reconstruction algorithm that is correct for every admissible history proves sufficiency constructively. Conversely, two admissible histories with the same record and different answers prove that no verifier using that record alone can be correct in general, however often its answers happen to agree with the truth.

The class of admissible histories gives the criterion its precision. If the map and object assignments are fixed, a retained membership relation answers every question about membership in a given grouping. If a new polygon is admissible, the same relation may not. Reading an alert's status from its own message is trivial, whereas independent verification requires evidence that excludes the answer. Table~\ref{tab:3} applies the criterion to the records available at each boundary of a monitoring system.

\begin{table}[!t]
\centering
\caption{Selecting evidence for independent verification}\label{tab:3}
\begin{tabularx}{\linewidth}{@{}>{\raggedright\arraybackslash}X>{\raggedright\arraybackslash}X>{\raggedright\arraybackslash}X@{}}
\toprule
\textbf{Claim to check} & \textbf{Sufficient record under stated conditions} & \textbf{What a narrower record can lose} \\
\midrule
The same object passes two tests & Keyed results of both tests, or their intersection for a fixed predicate & Separate totals omit correspondence \\
\addlinespace[2.5pt]
A region has no detected members & Group count with coverage established for every selected feature & A missing group can reflect missing evidence \\
\addlinespace[2.5pt]
A particular object persists & Object and region membership through the hold, or a stored per-object result & Region counts allow contributors to change \\
\addlinespace[2.5pt]
A regional alert changes state & The last $m+1$ results (Equation~\ref{eq:7}), with their timestamps if evaluations were skipped & The last $m$ results alone cannot tell a new start from a continuing alert \\
\addlinespace[2.5pt]
An episode began at a given time & History to the preceding break or reset, or a trusted onset checkpoint & A short suffix may contain only positives before resolution \\
\addlinespace[2.5pt]
A notification arrived & Matched receiver record with episode identity and transition & A rule result establishes no receipt \\
\bottomrule
\end{tabularx}
\footnotetext{The record must be interpreted with the applicable predicate, keys, versions and time convention. A stored intermediate can verify downstream computation. Checking the intermediate itself requires its inputs.}
\end{table}

The criterion yields a design procedure that works backwards from the strongest claim a rule must support. First, identify the spatial support and the unit whose condition must persist. Second, trace the proposed aggregations, use Equation~\ref{eq:4} and the two orders in Equation~\ref{eq:5} to find the first operation that would erase a required distinction, and record the keyed condition before it. Third, size the retained history from Equation~\ref{eq:7} for transitions, together with the timestamps that Equation~\ref{eq:6} needs if evaluations were skipped, or keep a break or checkpoint for onsets. Finally, specify the versions, availability flags and delivery records that distinguish the relevant histories. The same procedure can justify a compact numerical record for one claim and a full archive for another.

The model also states what a monitoring system must provide before such rules can be written. It must store complete geometric observations in commit order (R1), bind versioned reference data at evaluation time (R2) and let a rule choose its matching keys and point of aggregation by composing spatial and numerical operations in either order (R3). It must prune with indexes without changing the selected versions (R4), and it must sustain the evaluation clock and allow keyed projections, evaluation times and delivery records to be retained (R5). Section~\ref{sec:4} describes a system built to these requirements.

\section{System design}\label{sec:4}

\subsection{Native integration in the monitoring server}\label{sec:4.1}

We built geospatial observability into the Prometheus monitoring server and call the resulting server GeoPrometheus. Four kinds of data enter one process. Numerical series use the server's existing time-series store and ingestion paths. Time-stamped geometries enter GeoStore, a store designed for complete geometric observations (Section~\ref{sec:4.2}). Reference layers and keyed attribute tables are loaded into a versioned in-memory catalogue (Section~\ref{sec:4.3}).

One rule can use all of them because the extension controls where a query enters (Fig.~\ref{fig:2}). Queries sent to Prometheus's own interface keep their original path. Interactive spatial queries enter through a second interface, GeoQuery, and scheduled queries through the rule manager. On reload, the rule manager receives the new rules together with their spatial settings, and a group evaluation already under way keeps the settings it started with. Both kinds of query use GeoPromQL, which extends PromQL with spatial and table functions. Its \emph{parser} checks the expression and builds a syntax tree, its \emph{planner} cuts the tree into numerical and spatial stages, and its \emph{execution coordinator} runs the stages in order and passes results between them (Section~\ref{sec:4.4}). Spatial stages read GeoStore and the catalogue. Numerical stages run in the native PromQL engine, and an expression without a spatial part goes there unchanged.

The native engine needs no knowledge of the new stores. It reads its input through a storage interface, and for a mixed expression the coordinator supplies its own implementation of that interface, HybridQueryable. When the engine asks for an ordinary metric, HybridQueryable forwards the request to the time-series database or to remote storage. When it asks for the result of a spatial stage, HybridQueryable answers with \emph{virtual series}, labelled values that exist in memory for that query only. The engine cannot tell the two apart, so PromQL's own aggregations, comparisons and label matching work on results from every store, while each store keeps its own format and indexes.

Everything around the rule is reused: the scheduler that evaluates rule groups on a fixed clock, recording rules that write results back as series, the state machine that tracks each alert's label set through pending, firing and resolved states, and the notifier that delivers alerts to Alertmanager, the companion service that routes notifications. A spatial rule thus inherits the complete operational lifecycle of a monitoring rule, and an investigator who sends its expression to GeoQuery uses the same engine as the rule did.

We call this design \emph{native integration}: the rule itself specifies the cross-source operation, and the server executes it in process at evaluation time. Because the monitor evaluates spatial expressions over retained geometry, the rule author chooses the point of aggregation and the output key when writing the rule, and historical queries and scheduled rules can apply the same spatial predicate to a reference layer added later. An exporter evaluates its spatial tests in an external database and exposes their results, so the monitor holds only what the exporter exposed. A source adapter decides how to represent a valid observation, and the object keys it writes bound the identities that any later rule can follow. Within those keys the rule decides which observations count together (Section~\ref{sec:3}).

Results leave the evaluator through the channels the host already provides. A rule returns a numerical vector or scalar. Recording rules persist selected projections as ordinary series, and alerting rules attach state to the labels they return. Values exchanged inside an expression vanish after the evaluation, so materialising a spatial result for later temporal queries is an explicit choice of the rule author, as Section~\ref{sec:3.6} requires (R5).

Relative to the Prometheus v3.16.0 release, the extension changes five existing production source files. Three assemble the server, validate rules and route requests, and the other two add a per-query sample limit and millisecond time checks to the query engine and parser. The scheduler, numerical store, storage interface and notifier are unchanged, and most of the spatial code lives in new packages. A dedicated Go file in the server package assembles the spatial service and connects it to the host. An earlier prototype that placed spatial nodes inside the engine's own expression tree changed 145 lines of the engine and parser, against 22 in this design. Online Resource 1 (S1) itemises the changes.

\subsection{GeoStore: a geometry-native time-series store}\label{sec:4.2}

GeoStore stores geographic observations as a time-series database stores samples, but with a complete geometry as the atomic unit (R1). Points, multipoint scans, lines, multilines, polygons and multipolygons are ingested, made visible and recovered whole, so a query never sees half a scan or a perimeter without its holes. A series keeps its identity while its geometry changes, and attributes, which may be sparse, attach to the whole observation or to individual scan members. Collectors submit columnar batches keyed by metric, label set and observation time. An identical retransmission is acknowledged without a second copy, so a collector can safely retry after a timeout.

\begin{figure}[!t]
\hypersetup{pdfview=Fit}
\centering
\includegraphics[width=\textwidth]{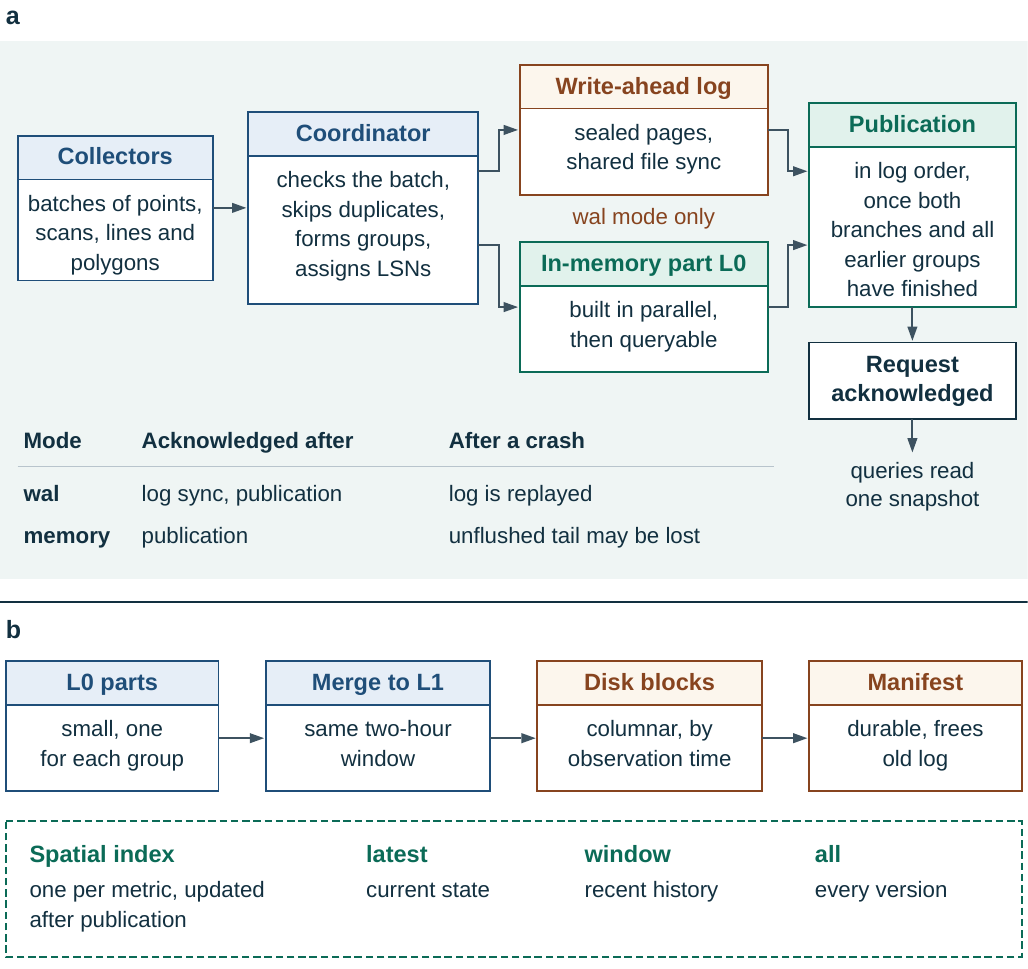}
\caption{The GeoStore commit path. \textbf{a}~Collectors submit columnar batches of complete observations. After validation and duplicate checks, each group receives log sequence numbers (LSNs) and follows two branches at once: write-ahead log pages that share file synchronisation, and an immutable in-memory part (level L0) that is queryable once installed. A group is published when both branches finish and all earlier groups are visible, and publication advances the snapshot that queries read. Memory mode skips the log branch, and the key lists when each mode acknowledges a request and what a crash can lose. \textbf{b}~Off the acknowledgement path, background work merges small parts into level L1 within a two-hour observation window, writes columnar disk blocks, publishes a durable manifest and reclaims covered log segments. Spatial indexes are maintained per metric after publication}\label{fig:4}
\end{figure}

The commit path overlaps durability with indexing (Fig.~\ref{fig:4}). The store groups validated observations, assigns each a log sequence number (LSN) and sends the group down two branches at once. One branch encodes write-ahead log pages \citep{mohan1992}, and each batch of sealed pages from the same segment shares one file synchronisation. The other builds an immutable in-memory part that is queryable once installed. A group becomes visible only when both branches have finished and all earlier groups have been published, so each query reads a consistent snapshot. In the default \emph{wal} mode a request is acknowledged once its log is synchronised and its observations are visible. \emph{Memory} mode skips the log for replayable sources and keeps the same snapshot semantics. Merging and columnar disk blocks follow the log-structured merge tree \citep{oneil1996} and run off the acknowledgement path (Online Resource 1, S2).

\subsection{A versioned reference catalogue}\label{sec:4.3}

Reference data change slowly, but every decision depends on which version was used (R2). At startup or reload, a loader reads keyed attribute tables from SQLite and spatial layers from SpatiaLite. It validates the declared keys, fields, geometries and coordinate systems, builds in-memory spatial and key indexes and closes the database. A successful reload publishes a new catalogue version. A running evaluation keeps the version it started with, and every interactive response that used reference data reports that version. Scheduled rules read the same in-memory catalogue and never query the source databases at evaluation time.

The server keeps coordinates as they arrive and never reprojects them. Each metric and each reference layer declares one coordinate reference system, and a predicate between two systems is rejected. Predicates are evaluated in the plane of the declared system, so an edge given in longitude and latitude is a straight line in degrees. Lengths and areas are planar as well, so they need a projection in metres, for which the server accepts EPSG:5070, an equal-area projection of the contiguous United States, and the Universal Transverse Mercator zones of WGS 84. A request for either over longitude and latitude is rejected rather than computed on a plane or a sphere. A source whose rule needs distances is therefore projected before it is written.

A mixed expression binds one GeoStore snapshot and one catalogue version for all its spatial stages, so the observation selection of Equation~\ref{eq:1} and the reference choice are fixed together. Numerical stages read the time-series store through its own interface at the same evaluation instant.

\subsection{A typed compiler for mixed expressions}\label{sec:4.4}

PromQL already defines how to select series, aggregate samples and match vectors by label. GeoPromQL keeps those semantics and adds spatial and tabular operations as typed function calls (R3). The following expression, for example, counts the vehicles whose latest report gives a speed at or above a limit, where the limit is itself a monitored series:

\par\smallskip\noindent\begin{minipage}{\linewidth}
\begin{lstlisting}
sum(geo_count(geo_attr_ge(
  geo_tsdb(car_location), "speed", scalar(max(speed_limit)))))
\end{lstlisting}
\end{minipage}\par\smallskip

\begin{figure}[!t]
\hypersetup{pdfview=Fit}
\centering
\includegraphics[width=\textwidth]{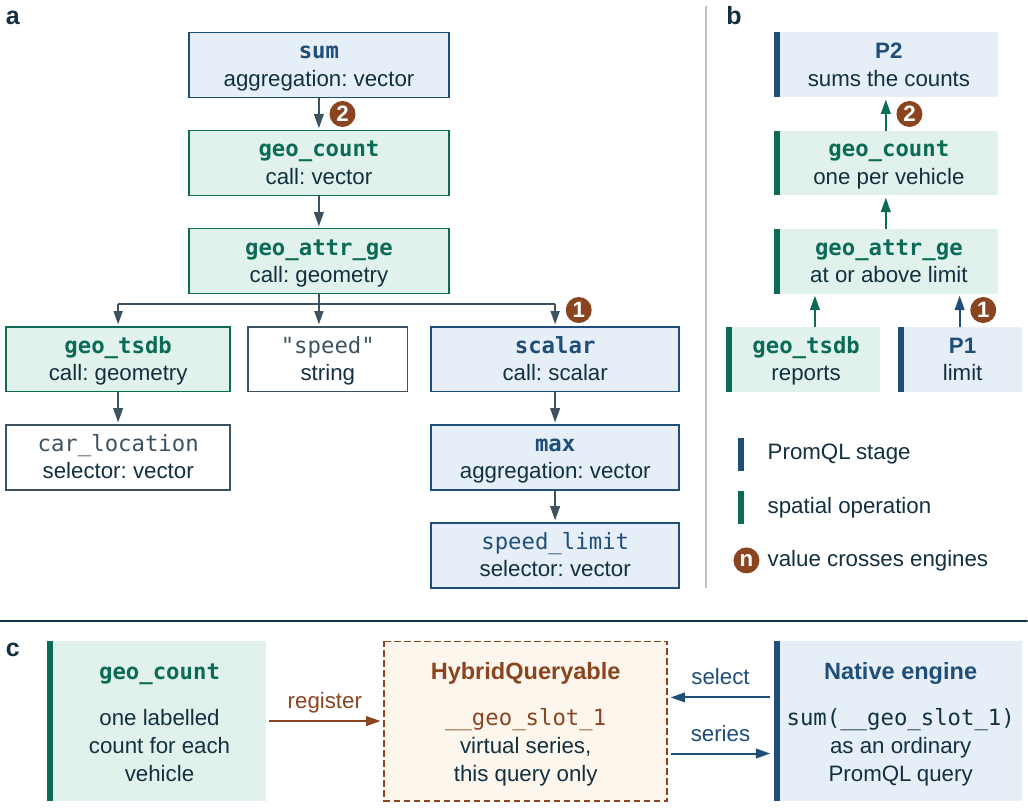}
\caption{From an expression to an execution plan, for the first example in Section~\ref{sec:4.4}. \textbf{a}~The syntax tree has nine nodes. Each box gives an operation, a selector or a literal and, below it, its kind and result type. The numbered circles mark the two edges at which the planner cuts the tree. \textbf{b}~The plan has five nodes: two PromQL stages (P1 and P2) and three spatial operations. Arrows follow results from the inputs to the root. Values cross between engines at the same two circles: the limit computed by the inner stage P1 (1) and the counts read by the outer stage P2 (2). \textbf{c}~The second crossing. The counts are registered in HybridQueryable as virtual series named \texttt{\us{}\us{}geo\us{}slot\us{}1}, which the native engine selects like any stored series. The query is shown without the wrapper that later removes the temporary name. The dashed outline marks the virtual storage}\label{fig:5}
\end{figure}

\emph{Parsing.} The parser copies the host's function registry, registers the spatial functions and adds two types, geometry and table, to the PromQL type system. The host grammar then builds the abstract syntax tree (AST), so aggregations, binary operators and matching clauses keep their native forms, and a recursive type check validates the whole tree. The example has nine nodes (Fig.~\ref{fig:5}a). The function around a selector also settles which store answers it. To the grammar, \texttt{car\us{}location} and \texttt{speed\us{}limit} are both vector selectors, but inside \texttt{geo\us{}tsdb} the first supplies label matchers for a spatial read, while the second remains an ordinary numerical read.

\emph{Planning.} The planner partitions the typed tree into a dependency graph (Algorithm~\ref{alg:1}). We call an operation on spatial or reference data a \emph{Geo} node and a maximal connected region of native PromQL a \emph{Prom} stage. From the root, the planner walks each native branch down to its first Geo call, records that call's position in the source and compiles it recursively, so a native expression inside a spatial call starts a new Prom stage at any depth. Identical deterministic Geo operations with the same parameters and inputs are created once, which turns the tree into a directed acyclic graph. Native reads are never merged, because independent reads need not see equal data. In the example, the nine syntax nodes become five plan nodes (Fig.~\ref{fig:5}b): a Prom stage for the limit (P1), three Geo nodes that read, filter and count, and a Prom stage for the outer sum (P2).

\begin{algorithm}[!t]
\caption{Constructing the logical plan from a typed expression. The shared map belongs to one request. The operation \texttt{unwrap} looks through parentheses and step-invariant wrappers without modifying the input tree}\label{alg:1}
\begin{lstlisting}
Build(e)
  if unwrap(e) is a registered Geo call g
    (op, parameters, operands) = decode(g)
    inputs = [Build(child) for child in operands]
    key = (op, canonical(parameters), identities(inputs))
    return find_or_create(shared, key, g, inputs)
  stage = new_native_stage(e)
  for each first Geo call g on a branch below e
    producer = Build(g)
    stage.sources.append((span(g), producer))
    stage.inputs.add_once(producer)
  return stage
\end{lstlisting}
\end{algorithm}

\emph{Execution.} The coordinator evaluates the plan from its inputs to its root at one evaluation time. P1 is plain PromQL, and the native engine returns a scalar that becomes the limit of the spatial filter. The Geo nodes then return one count for each vehicle. To pass these counts on, the coordinator registers them in HybridQueryable as virtual series under a temporary name, \texttt{\us{}\us{}geo\us{}slot\us{}1}, and replaces the spatial part of the query text with a selector for that name (Fig.~\ref{fig:5}c). P2 is now an ordinary PromQL query. The native engine parses it, asks the storage interface for \texttt{\us{}\us{}geo\us{}slot\us{}1}, receives the counts and sums them. The virtual series disappear when the stage ends and never reach the time-series store.

The same steps join all four kinds of source. The next rule filters a scan by a changing confidence threshold, counts the remaining detections by state and keeps the states whose counts exceed a limit listed in a table:

\par\smallskip\noindent\begin{minipage}{\linewidth}
\begin{lstlisting}
geo_count_by(
  geo_attr_ge(geo_tsdb(fire_hotspots, 10m), "confidence",
              scalar(avg(confidence_threshold))),
  geo_static(us_states), "state_code"
) > on(state_code)
  static_value(static(state_limits), "limit", "state_code")
\end{lstlisting}
\end{minipage}\par\smallskip

The threshold is a numerical series, the scan a time-stamped multipoint geometry, the states a polygon layer and the limits a table. The 18 nodes of its syntax tree become six Geo nodes and two Prom stages. At a threshold of 0.90 the grouped count returns 2, 1 and 0 for Oklahoma, Texas and Kansas, and the table gives each state a limit of one. Counts and limits reach the outer comparison as two sets of virtual series, so its label matching, \texttt{on(state\us{}code)}, is native PromQL over results from GeoStore and from the catalogue. The rule keeps Oklahoma.

Values also cross the boundary in the other direction. A scalar can set a spatial threshold, the keys of a vector can select observations, and the keys and values together can be placed at reference locations. Selection by key is a semijoin that returns the observed geometries and times, whereas placement builds new features from the catalogue. Keeping the two operations distinct prevents a current reference location from silently replacing an observed position. Stages can therefore be composed in four ways: ranking spatial counts (Geo $\rightarrow$ Prom), locating filtered readings (Prom $\rightarrow$ Geo), ranking observations and recovering their geometries (Geo $\rightarrow$ Prom $\rightarrow$ Geo) and comparing threshold-dependent spatial counts with tabulated limits (Prom $\rightarrow$ Geo $\rightarrow$ Prom). The third path answers, for example, which five vehicles in drive gear inside a district reported the highest speeds and where they were when they did so:

\par\smallskip\noindent\begin{minipage}{\linewidth}
\begin{lstlisting}
geo_select_by(E, topk(5, geo_point_value(E, "speed")), "car_id")
\end{lstlisting}
\end{minipage}\par\smallskip

Here \texttt{E} abbreviates the vehicles in drive gear within the district. One branch projects their speeds for native ranking, the other retains \texttt{E}, and the semijoin returns the five vehicles' original positions, observation times and attributes. Because \texttt{E} is a shared node, the scan runs once.

Partitioning preserves results. Consider a successful evaluation with fixed source selections, deterministic operators and one sample per projected label set. Each temporary selector, once its temporary name has been removed (Fig.~\ref{fig:5}c), then yields exactly the projected labels and values at the evaluation instant, so every native operator receives the same operands as in a direct evaluation of the typed tree, and induction in dependency order gives equality at the root. Sharing a deterministic node leaves the argument intact. The executor releases a shared value after its last consumer, and when a chain of spatial predicates has a single consumer it fuses them into the scan and counts directly.

All mixed stages evaluate at one instant, which keeps the semantics exact. The compiler rejects mixed range queries, spatial results inside PromQL subqueries and time modifiers on spatial selectors, because a temporary projection holds only the value at the evaluation time. A history of spatial results is obtained by recording the projection with a recording rule under a key the author chooses, which is the retention decision of Section~\ref{sec:3.6}. The same mechanism shares work across rules. One grouped recording rule can count candidate objects once per band and feed hundreds of alerts, each of which keeps its own state (Section~\ref{sec:5.3}).

\subsection{Version-correct spatial indexing}\label{sec:4.5}

Spatial indexes speed up monitoring queries only if they preserve Equation~\ref{eq:1} (R4). GeoStore therefore selects the observation version first and prunes spatially second. Each metric can declare one of three index scopes. A \emph{latest} index tracks each series' newest observation for current-state queries. A \emph{window} index covers versions within a rolling interval of server time for repeated look-backs over recent history. An \emph{all} index summarises every version, keeping recent pages in memory and older pages in derived files. Indexes are maintained asynchronously after publication, so writers never wait for them.

Each geometry type gets the structure that suits its updates. Moving points use a uniform grid over current positions. A main-memory comparison found the grid and the R-tree competitive with each other once both used a secondary index on object identifiers, which leaves the choice to factors such as ease of implementation \citep{sidlauskas2009}. Scans use a grid over their members, so a query inspects only the members near its window. Lines and polygons use bounding boxes \citep{guttman1984} that exclude disjoint geometries and pass overlapping ones to the exact tests of Section~\ref{sec:3.3}.

The index is used only where its version information is sufficient. If it shows that a series' newest visible observation lies outside the query window, the observation need not be read, and the older position inside the window is suppressed as Equation~\ref{eq:1} requires. If the index lags behind recent writes, or the query time falls outside its scope, the evaluator reads the underlying series instead. When more than half of a scan's members are candidates, the grid saves little and the evaluator inspects the scan sequentially. A historical query never moves the index window to its own evaluation time. A query therefore returns the same answer with or without an index.

\subsection{Evidence available for verification}\label{sec:4.6}

Section~\ref{sec:3.6} lists the records that a verifier may need. GeoPrometheus keeps or reports most of them itself, and a deployment arranges the rest (Table~\ref{tab:4}). Observations stay in GeoStore with their geometry and time, so a past evaluation can be queried again, although reports that arrived after it are then visible too (Section~\ref{sec:3.2}). Recording rules save any keyed projection as an ordinary series, stamped with its evaluation time. Prometheus stores each pending or firing alert as a series, and interactive replies that use reference data name the catalogue version.

\begin{table}[!t]
\centering
\caption{Evidence for verifying a decision}\label{tab:4}
\begin{tabularx}{\linewidth}{@{}>{\raggedright\arraybackslash}p{2.5cm}>{\raggedright\arraybackslash}X>{\raggedright\arraybackslash}X@{}}
\toprule
\textbf{Evidence} & \textbf{Kept or reported by GeoPrometheus} & \textbf{Collected by the deployment} \\
\midrule
Observations & Complete geometries with their times, queryable at past evaluation times & Which late reports arrived after the evaluation \\
\addlinespace[2.5pt]
Keyed conditions & One sample per returned key at each evaluation & The recording rules that select them \\
\addlinespace[2.5pt]
Evaluation times & Sample timestamps and a count of missed group evaluations & A rule that returns a value at every evaluation \\
\addlinespace[2.5pt]
Alert states & Pending and firing states as series & --- \\
\addlinespace[2.5pt]
Reference version & Named in interactive replies that used reference data & The version in force when a rule ran, and copies of earlier versions \\
\addlinespace[2.5pt]
Notifications & Sent to Alertmanager with labels and start time & The log of the receiver \\
\addlinespace[2.5pt]
One archived record per decision & Not implemented yet & Assembled by the replay programs in this study \\
\bottomrule
\end{tabularx}
\footnotetext{The middle column states what the current implementation provides. The right column lists what a deployment arranges until archiving is automatic.}
\end{table}

These functions are implemented, and the replays of Section~\ref{sec:5} rely on them. Automatic archiving is not implemented yet. The system does not combine the evaluation times, the catalogue version that a rule used, the observations it could see and the receipt of the notification into one record per decision. In our experiments the replay programs collected these items, and Section~\ref{sec:6.4} returns to this extension.

\section{Evaluation}\label{sec:5}

We evaluated the system on five research questions (RQs). The first three test the system itself. RQ1 asks whether one rule can combine heterogeneous geographic sources while preserving identity, geometry and version semantics. RQ2 measures how fast GeoStore ingests and serves geometry time series and how much version-correct indexes save. RQ3 asks whether spatial rule groups keep their evaluation clock at scale. The last two address the scientific question of Section~\ref{sec:1}. RQ4 measures how aggregation order, the timing of observations and the evidence retained affect alerts and what can be verified about them, and RQ5 compares native rules with two exporter designs when a spatial reference is defined after deployment. Three case studies replay real observations of wildfire smoke, road traffic and vessels. Their rules and thresholds were chosen to demonstrate and test the functions of the system and are not proposed as operational criteria for air quality, traffic or navigation. We ran the experiments on one workstation with an Intel Core Ultra 9 285K processor under Windows Subsystem for Linux 2. The GeoPrometheus experiments used the revision tagged geoprometheus-v1.0.0, except that the write comparisons in Section~\ref{sec:5.2} used geoprometheus-v1.1.0 and the tests of process loss used both (see Code availability). The storage and index tests assigned separate logical processors to servers and clients. The harbour monitors ran concurrently. Online Resource 1 (S1--S11) gives the build details, protocols and expressions. OpenAI Codex and Anthropic Claude assisted in software implementation, experiment execution and manuscript refinement, working from the authors' designs and drafts (see the AI Use Declaration). Separate scripts verified the reported experimental results, and Online Resource 1 (S8) states what they share with the system. The figures were drawn with Matplotlib 3.11.2.

\subsection{RQ1: Can one rule combine heterogeneous geographic sources correctly?}\label{sec:5.1}

\begin{figure}[!t]
\hypersetup{pdfview=Fit}
\centering
\includegraphics[width=\textwidth]{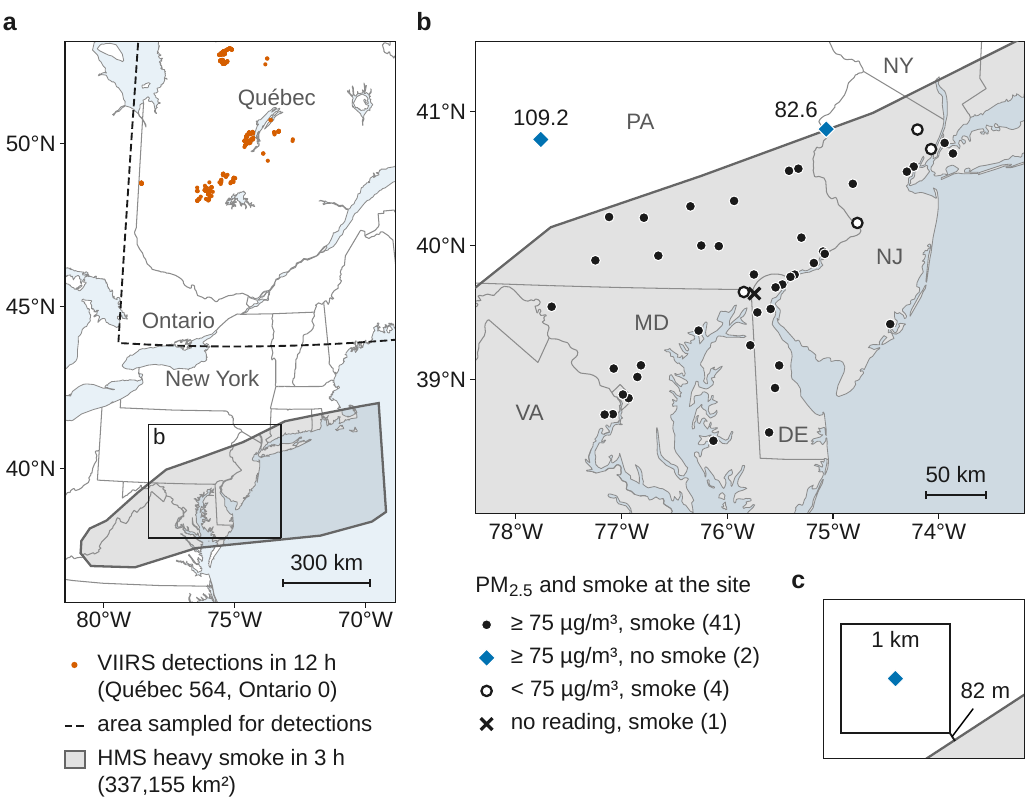}
\caption{Geographic inputs to the wildfire-smoke replay at one evaluation, the hour ending at 15:00 Coordinated Universal Time (UTC) on 8 June 2023 in the archived replay. \textbf{a}~Satellite fire detections over Canada in the preceding 12 h from the Visible Infrared Imaging Radiometer Suite (VIIRS, dots) and heavy smoke from the Hazard Mapping System (HMS) in the preceding 3 h, clipped to the study extent (shading). The area sampled for detections is 80{\textdegree}W--60{\textdegree}W and 44{\textdegree}N--55{\textdegree}N. The dashed line marks its western and southern limits, and the counts for Qu{\'{e}}bec and Ontario refer only to this area. The box marks the area of \textbf{b}. \textbf{b}~The 48 US monitoring sites, classified by hourly fine particulate matter (PM$_{2.5}$) concentration and by whether the 1 km $\times$ 1 km square around each site intersects the smoke. Filled circles mark the 41 sites at or above 75 {\textmu}g/m$^{3}$ that intersect it, diamonds with readings the two that do not, open circles the four sites below 75 {\textmu}g/m$^{3}$ and the cross the site without a reading. \textbf{c}~The square of one New Jersey site, which ends 82 m short of the smoke outline. It illustrates the test and not the accuracy of the outline, which analysts draw by hand on satellite images \citep{liu2024}. Two-letter codes are US postal abbreviations. Data from \citet{epa2026}, \citet{noaa2023}, \citet{nasa2025} and \citet{naturalearth2022}}\label{fig:6}
\end{figure}

We first replayed the wildfire smoke of June 2023 with all four source types in one deployed rule group (Fig.~\ref{fig:6}; Online Resource 1, S7). The 720-hour replay covered 48 US air-quality monitoring sites and seven receiving jurisdictions and combined hourly fine particulate readings, polygons of heavy smoke from the Hazard Mapping System, satellite fire detections over Canada, static station locations and windows, administrative boundaries and keyed limits. The limit was set to 75 {\textmu}g/m$^{3}$ at every station as a research threshold. The windows are 1 km squares around the stations. Because their size is a distance, they and the smoke were stored in EPSG:5070, and all other geometry in longitude and latitude (Section~\ref{sec:4.3}). An ordered group of 62 recording rules and five alert rules ran every 500 ms, advancing one source hour per evaluation, and a local receiver recorded the notifications. One deployed expression followed the Geo $\rightarrow$ Prom $\rightarrow$ Geo path: a table supplied station limits to a native comparison, and the surviving readings returned to the spatial evaluator for location and grouping. A separate program reconstructed the source selections, spatial predicates and expected states. In each of two replays, one with the archived measurement channels and one with the channels updated after the agency's data advisory \citep{epa2024}, the reconstruction matched all 25,200 policy--jurisdiction--hour states and all 257 in-period notifications.

Small constructed inputs then exercised all four composition paths of Section~\ref{sec:4.4} through GeoQuery, and the compiled plans contained four, three, six and eight logical nodes. Ranking state counts of three, one and one returned Oklahoma with three. Filtering temperatures above 35 selected station S1, and locating it returned its reading of 36.5 at the reference coordinates ($-$97.5, 35.5). In the vehicle query, seven observations passed the spatial and gear predicates and six supplied speeds, including a measured zero. The two occurrences of the eligibility filter compiled to one node, and the semijoin returned the five expected original observations. When a newer report moved the fastest vehicle out of the polygon, changed its gear to neutral and set its speed to zero, the previously excluded vehicle with a measured zero entered the selection.

Observation and reference versions behaved as Section~\ref{sec:3.2} requires. Raising the numerical threshold from 0.90 to 0.95 changed the state counts from (2, 1, 0) to (1, 1, 0), after which no state exceeded its limit. Changing Oklahoma's limit in the source table left the result at the original instant unchanged until the catalogue was reloaded, and after the reload the same expression at the same instant returned an empty vector. In a late-arrival test with reports at 10:00 and 10:10 and a five-minute validity, a query at 10:07 found only an expired report. After an observation dated 10:05 arrived, a fresh query for 10:07 returned a polygon enclosing 102 km$^{2}$ and a line 8 km long, while a snapshot opened earlier kept its original answer. An empty scan that declared coverage of Oklahoma and Texas returned zero for both states and no sample for Kansas.

Spatial predicates agreed with established implementations. Point membership matched SpatiaLite's \texttt{ST\us{}Covers} in all 36,000 point--state classifications, which included 1,200 boundary vertices tested at their exact coordinates and at four neighbouring floating-point positions. For 10,000 generated single and multipart lines and polygons in EPSG:5070, intersection results and areas were identical to those of PostGIS 3.6.4 before and after the store was reopened, and lengths differed by at most $3\times10^{-11}$ m.

\textbf{Answer.} A single rule can combine dynamic geometries, static layers, keyed tables and numerical series in either order while preserving object identity, observation versions and reference versions, and a 67-rule group built from such rules reproduces its expected alerts exactly.

\subsection{RQ2: How fast can geometry time series be ingested and queried?}\label{sec:5.2}

We compared GeoStore's write-ahead log (wal) mode with synchronous binary COPY into TimescaleDB 2.29.2 on PostgreSQL 17.10 with PostGIS 3.6.4. Both acknowledged writes after synchronising their logs. GeoStore's memory mode acknowledged observations once they became visible. Each service had four logical processors and 8 GiB of memory on the same host. GeoStore kept its default settings, and each baseline used the fastest of the settings that we had tried for it. Neither GeoStore nor TimescaleDB maintained a spatial index in these tests. In each of three ten-minute runs, 500 independent connections wrote synthetic observations in batches of 50 positions or ten scans of 128 members. We report medians. After a restart, every acknowledged observation was present exactly once. In separate wal runs this also held after we had killed the server process during the writes (Online Resource 1, S3).

\begin{figure}[!t]
\hypersetup{pdfview=Fit}
\centering
\includegraphics[width=\textwidth]{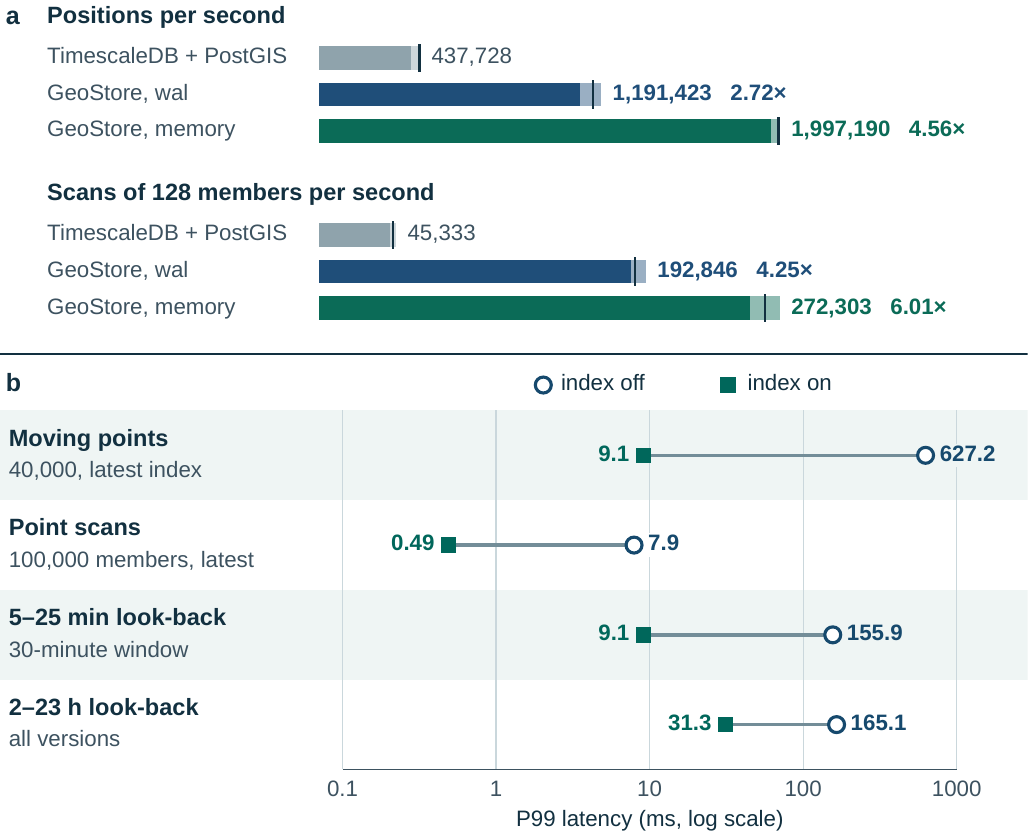}
\caption{Ingestion and selective query performance. \textbf{a}~Acknowledged observations per second with 500 connections over ten minutes, for positions and for scans of 128 members, each group drawn to its own scale, on services limited to four logical processors and 8 GiB. Dark lines mark the medians of three runs, and the light ends of the bars show their range. Labels give the median and its ratio to TimescaleDB with PostGIS under synchronous commit. The memory mode acknowledges visibility before persistence. \textbf{b}~99th-percentile latency (P99) of selective spatial queries under concurrent writes with indexing disabled (open circles) and enabled (filled squares), on a logarithmic scale. Each marker is the median of three run-level percentiles}\label{fig:7}
\end{figure}

GeoStore in wal mode acknowledged 1.19 million positions and 192,846 scans per second, 2.72 and 4.25 times the respective rates of TimescaleDB (Table~\ref{tab:5}, Fig.~\ref{fig:7}a). The 99th percentile (P99) of batch latency was 66 ms for positions and 61 ms for scans, against 472 and 509 ms for TimescaleDB, and GeoStore used 75\% and 81\% less service CPU time per observation. In a separate test with ten points per batch and 4 GiB per service, its rate was 1.35 times that of InfluxDB OSS 2.7.12 with 100 connections and 3.37 times with 500 (Online Resource 1, S3).

\begin{table}[!t]
\centering
\caption{Sustained ingestion with 500 concurrent connections over ten minutes}\label{tab:5}
\setlength{\tabcolsep}{4pt}
\begin{tabularx}{\linewidth}{@{}>{\raggedright\arraybackslash}X>{\raggedleft\arraybackslash}p{1.6cm}>{\raggedleft\arraybackslash}p{1.6cm}>{\raggedleft\arraybackslash}p{2.2cm}>{\raggedleft\arraybackslash}p{2.05cm}@{}}
\toprule
\textbf{Measure} & \textbf{GeoStore wal\textsuperscript{a}} & \textbf{GeoStore memory\textsuperscript{b}} & \textbf{TimescaleDB\textsuperscript{a}} & \textbf{wal $\div$ TimescaleDB} \\
\midrule
Positions acknowledged per second & 1,191,423 & 1,997,190 & 437,728 & 2.72 \\
Scans acknowledged per second & 192,846 & 272,303 & 45,333 & 4.25 \\
Position batch latency, P99 (ms) & 66.0 & 30.8 & 471.5 & 0.14 \\
Scan batch latency, P99 (ms) & 60.5 & 33.2 & 508.7 & 0.12 \\
\bottomrule
\end{tabularx}
\footnotetext{Each service ran in a container limited to four logical processors and 8 GiB. TimescaleDB 2.29.2 ran with PostGIS 3.6.4. A position batch held 50 points and a scan batch ten scans of 128 members. P99 is the 99th percentile. Values are medians of three ten-minute runs. Over the three rounds, the wal-to-TimescaleDB ratio of the rates was 2.60--2.96 for positions and 4.20--4.46 for scans. Rates include responses in flight at the end of the ten-minute interval. Every acknowledged observation was verified after a clean restart.}
\footnotetext{\textsuperscript{a}~Acknowledged only after a synchronous log write.}
\footnotetext{\textsuperscript{b}~Acknowledged once the observations were visible.}
\end{table}

On warmed data, GeoStore's full-duplex Lookup protocol achieved higher throughput than TimescaleDB's binary prepared statements in all 48 comparisons. It also gave lower P99 latency and used less service CPU time per request in all 48. Across six query shapes, the geometric mean throughput ratio was 2.05 with one connection and 1.62 with eight. For single-key retrieval of a historical observation, the ratio ranged from 1.18 to 1.96 across eight comparisons. With eight connections in wal mode, it retrieved 97,187 historical positions or 91,723 scans per second. In a separate test of complete lines and polygons, GeoStore had higher throughput than TimescaleDB with PostGIS in all 24 paired runs. The median ratios for the four geometries ranged from 1.26 to 1.91 (Online Resource 1, Table S4).

Under concurrent writes, indexing reduced P99 latency by factors of 5.3 to 68.8 across four selective queries (Fig.~\ref{fig:7}b). We ran three pairs of trials per workload, each trial lasting at least 300 s, and checked each answer against a visible prefix of the input. For 40,000 positions updated every second, the latest index reduced the observations read per query from 40,000 to about 40. Throughput rose from 10 to 1,265 queries per second and P99 fell from 627 to 9 ms. For a new 100,000-member scan every second, the grid inspected about 165 members per query, raising throughput from 1,072 to 19,478 queries per second and lowering P99 from 7.9 to 0.49 ms. Over 10,000 tracks, a 30-minute index cut P99 for look-backs of 5--25 minutes from 156 to 9 ms. An all-history index cut P99 for look-backs of 2--23 hours from 165 to 31 ms, reserving 57 MiB and storing 549 MiB of derived files. In a write-only test, maintaining the latest index lowered throughput by a median of 10.4\% for moving points and 4.4\% for scans and raised the CPU time of scan writes by 71\% (Online Resource 1, S4).

\textbf{Answer.} With synchronous durability, GeoStore ingested positions at 2.7 times the rate of TimescaleDB with PostGIS and scans at 4.3 times its rate. For ten-point batches, its throughput was 1.4 times that of InfluxDB with 100 connections and 3.4 times with 500. On warmed data, Lookup delivered higher throughput than TimescaleDB's binary prepared statements for all six query shapes. Version-correct indexes cut the P99 latency of selective queries by factors of 5.3 to 68.8 without changing any answer.

\subsection{RQ3: Can spatial rule groups keep their evaluation clock?}\label{sec:5.3}

A rule with a hold can miss a short break when an evaluation is skipped, so a spatial monitor must keep its schedule. We placed 100,000 simulated moving points in 20 bands of 25 fences each, with every point confined to its band. Each of 500 alerts required the number of points inside its fence to stay above half of the fence's assigned population for ten seconds, and the group ran every five seconds. We compared a grouped layout, in which one recording rule per band counted all of the band's fences and fed the 500 alerts, with a per-fence layout, a diagnostic that counted each fence separately. At full load the two layouts visited 100,000 and 2.5 million candidate points per evaluation before spatial pruning.

The grouped layout finished all 100 evaluations on time across two 20-interval runs and a five-minute extension. An evaluation took a median of 1.46 s and at most 1.71 s, about a third of the interval. In the extension the receiver matched all 5,850 expected in-period notifications. The P99 time from scheduled transition to receipt was 1.772 s, excluding the deliberate hold. The per-fence layout ran only three times, took 20 to 60 s each time and skipped the other 17 evaluations. All 1,500 counts were correct. At those evaluations, 200 alert states differed from the uninterrupted schedule. Applying Equation~\ref{eq:6} at the actual evaluation times accounted for all 200 differences. The receiver saw none of the 1,850 notifications expected on the uninterrupted schedule.

\textbf{Answer.} Sharing the spatial work across 500 alerts kept the group on its five-second clock over 100,000 moving objects. The per-fence layout also counted correctly, but it skipped 17 of its 20 evaluations, and 200 of its alert states differed from the uninterrupted schedule. A monitor that skips evaluations can miss a break in continuity even when every count is correct.

\subsection{RQ4: How do aggregation order, observation timing and retained evidence affect alerts and their verification?}\label{sec:5.4}

The wildfire-smoke replay of Section~\ref{sec:5.1} shows that the level at which sources are matched can change the alerts. Three rules used the same readings, smoke polygons and satellite detections. Matching high readings to smoke anywhere in the study area gave 40 alert starts in the archived replay, and matching them to smoke at any reporting site in the same jurisdiction would have given 31. The deployed rule, called the joint rule below, matched each high reading to smoke at its own site and gave the same 31 starts. The three rules rested on 732, 608 and 603 supporting station-hours. The last two therefore lead to the same alerts on different evidence, because the jurisdiction-level match also counted five station-hours at sites outside the smoke. The 31 starts of the joint rule stayed the same with station squares of up to 40 km, with smoke edges moved by up to 20 km and with finer provincial boundaries. They also stayed the same without the condition that satellites had detected a fire in the last 12 hours, which held in 710 of the 720 hours (Online Resource 1, S8). The identity of the stations matters as well. In one three-evaluation interval in Delaware the contributor counts were one, two and two, yet no station contributed throughout, so the joint rule, which counts by jurisdiction, fired while the object-level test of Equation~\ref{eq:5} failed. Among the 31 joint resolutions, five shared the count sequence (2, 2, 1, 0) but arose from three different combinations of map availability and remaining high readings.

The deployed rule used each smoke polygon for three hours after its image was taken and required the condition to hold for two hours, or three hourly evaluations. Each of the 31 joint starts rested on a single image time, and 24 of the 31 episodes fired for one hour only. We therefore recomputed the joint rule over the archived inputs for 72 combinations of validity, hold and delay before a polygon becomes available (Table~\ref{tab:6}; Online Resource 1, S8). The results follow the condition $V-d>D$ of Section~\ref{sec:3.5}. In the 39 settings where one polygon can outlast the hold, the rule started 24 to 43 times. In the other 33 it started at most seven times, and only where a later image continued the condition. With the deployed settings, an assumed delay of one hour left no start at all, and extending the validity to four hours restored 28. Validity, hold and expected delay should thus be set together. Otherwise an alert can depend more on the schedule of a product than on the smoke it describes.

\begin{table}[!t]
\centering
\caption{Starts of the joint smoke alert for different polygon validities and alert holds}\label{tab:6}
\begin{tabularx}{\linewidth}{@{}>{\raggedright\arraybackslash}X>{\raggedleft\arraybackslash}p{1.35cm}>{\raggedleft\arraybackslash}p{1.35cm}>{\raggedleft\arraybackslash}p{1.35cm}>{\raggedleft\arraybackslash}p{1.35cm}>{\raggedleft\arraybackslash}p{1.35cm}>{\raggedleft\arraybackslash}p{1.35cm}@{}}
\toprule
\textbf{Validity $V$ (h)} & \textbf{$D=0$ h} & \textbf{$D=1$ h} & \textbf{$D=2$ h} & \textbf{$D=3$ h} & \textbf{$D=4$ h} & \textbf{$D=5$ h} \\
\midrule
1 & \textbf{39} & 0 & 0 & 0 & 0 & 0 \\
2 & \textbf{40} & \textbf{38} & 0 & 0 & 0 & 0 \\
3 & \textbf{36} & \textbf{32} & \textbf{31}\textsuperscript{a} & 7 & 7 & 6 \\
4 & \textbf{38} & \textbf{35} & \textbf{32} & \textbf{27} & 7 & 6 \\
5 & \textbf{41} & \textbf{36} & \textbf{35} & \textbf{28} & \textbf{27} & 6 \\
6 & \textbf{43} & \textbf{38} & \textbf{36} & \textbf{31} & \textbf{28} & \textbf{24} \\
\bottomrule
\end{tabularx}
\footnotetext{Starts over the 720 hours of the archived replay, with polygons available as soon as their image was taken ($d=0$). $D$ is the hold. Bold marks settings in which one polygon can outlast the hold, $V-d>D$. All values were recomputed from the archived inputs.}
\footnotetext{\textsuperscript{a}~Settings of the deployed rule.}
\end{table}

Retained annotations can also mislead. Prometheus updates the annotations of an alert only while its rule returns the alert, so a resolving notification repeats the last positive values. At all 128 in-period resolutions of each replay, the count annotation showed such a value, although the rule had already dropped the jurisdiction. An investigator who read it as a current measurement would misinterpret every resolution. A spatial query at the resolving instant separates an expired footprint from an observed disjoint relation, provided the original observation remains available.

\begin{figure}[!t]
\hypersetup{pdfview=Fit}
\centering
\includegraphics[width=\textwidth]{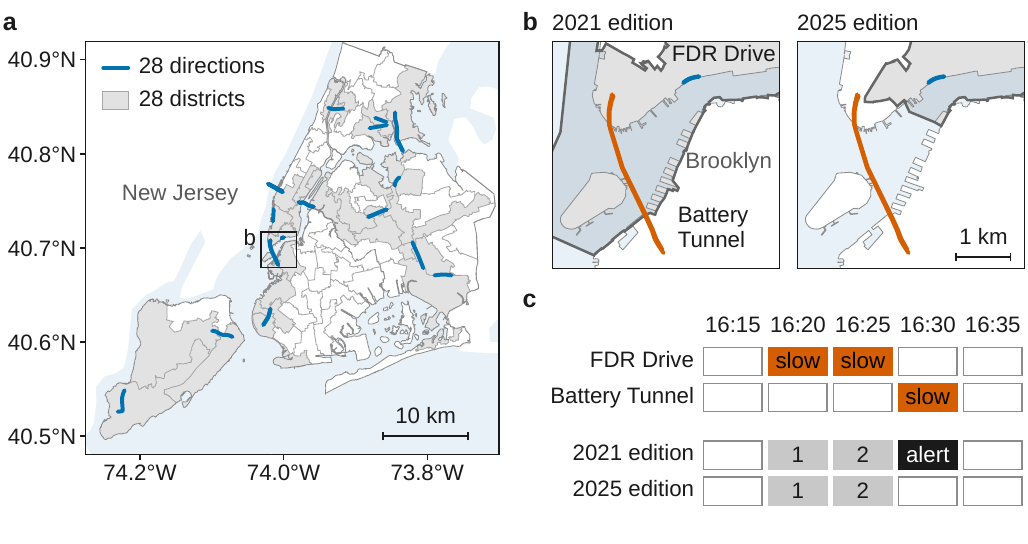}
\caption{The road-network replay under two editions of the district boundaries. \textbf{a}~The 28 sampled road directions (thick lines, on which opposite directions overlap) and the 28 State Assembly districts that they cross in the 2021 edition (shading). The box marks the area of \textbf{b}. \textbf{b}~District 65 (shading) and two sampled roads in Lower Manhattan, FDR Drive and the Brooklyn--Battery Tunnel. Line colours show the state of each road at 16:30, when the tunnel was slow and FDR Drive was not. In the 2021 edition the district extends over the water and takes in about three quarters of the tunnel. In the 2025 edition it leaves the tunnel out. \textbf{c}~Five evaluations on 10 April 2022 in local time. The upper rows mark when a speed was below half its historical reference (slow). The lower rows count the successive evaluations at which District 65 met the condition of the rule, and the alert starts at the third. Data from \citet{nycdot2026}, \citet{nycdcp2026}, \citet{census2025} and \citet{naturalearth2022}}\label{fig:8}
\end{figure}

To test which evidence a verifier needs, we applied the design procedure of Section~\ref{sec:3.6} to a road-network replay (Fig.~\ref{fig:8}). Twenty-eight directional road segments with speed reports (Online Resource 1, S6.1) were assigned to New York State Assembly districts under the 2021 and 2025 boundary editions, giving 30 district codes, two editions, eight Sundays and 144 five-minute evaluations per day, from 05:00 to 17:00 local time. A district fired when, at each of three successive evaluations, all its sampled directions had valid comparisons and at least one speed was below half its historical reference. The slow direction could change between evaluations. The verifier received the selected observations and the rules but not the notifications, their onset times or the internal alert states.

Table~\ref{tab:7} compares the transitions and onsets that a verifier reconstructs from each record with those delivered. Four complete evaluations with the original memberships and availability flags verified all 920 in-period transitions, with no spurious transition among the 68,200 other evaluations, as Equation~\ref{eq:7} predicts for a rule that fires at the third evaluation and skips none. An episode runs from the evaluation at which a district starts firing, its onset, to its resolution. The same four evaluations dated the onset of only 8 of the 451 resolved episodes. All eight resolved at the fourth evaluation of a day, so the window reached the daily reset, where the state is known. Dating an onset needed a median of 6 retained evaluations, 18 at the 95th percentile and up to 66, and tracing back to a break or daily reset recovered all 451.

\begin{table}[!t]
\centering
\caption{Effects of changing the retained evidence in the district replay}\label{tab:7}
\begin{tabularx}{\linewidth}{@{}>{\raggedright\arraybackslash}X>{\raggedleft\arraybackslash}p{2.3cm}>{\raggedleft\arraybackslash}p{1.9cm}>{\raggedleft\arraybackslash}p{2.7cm}@{}}
\toprule
\textbf{Evidence supplied} & \textbf{Transitions correctly reconstructed} & \textbf{Spurious transitions} & \textbf{Onsets correctly reconstructed at resolution} \\
\midrule
Original memberships and full history & 920 & 0 & 451 \\
Only the last four evaluations & 920 & 0 & 8 \\
Availability flags removed\textsuperscript{a} & 802 & 257 & 369 \\
Latest map used for both editions\textsuperscript{b} & 859 & 96 & 417 \\
\bottomrule
\end{tabularx}
\footnotetext{Each row changes one aspect of the full record and keeps the rest. Denominators are 920 delivered transitions, 68,200 evaluations without a transition and 451 in-period resolutions. The other onsets were withheld in the second row and wrong or missed in the last two. Of the 68,200 evaluations, 3,456 belong to three district--edition pairs without a sampled road, where no transition could occur. The 2025 memberships give roads to two of these pairs, and 50 of the 96 spurious transitions in the last row fall there.}
\footnotetext{\textsuperscript{a}~The verifier assumed that directions outside the slow list were observed and not slow.}
\footnotetext{\textsuperscript{b}~The verifier applied the 2025 memberships to both editions.}
\end{table}

In the last two rows of Table~\ref{tab:7}, the verifier filled a gap in its evidence with an assumption. Without availability flags, it took every direction not listed as slow to be observed and not slow. It reconstructed 802 transitions correctly but also reported 257 that never occurred. Only 229 of the 802 count as verified under Equation~\ref{eq:8}, since the others depend on which unlisted directions were missing. Applying the latest map to both editions likewise gave 96 spurious transitions. Across the two editions, 89 of 31,104 paired evaluations differed in their signed transition. Geometry changed in all 27 districts that had sampled roads in both editions, but the set of sampled roads changed in only two of them. Three further districts had sampled roads in one edition only. A historical membership list therefore preserves a distinction that the district code cannot. For example, District 65 takes in most of the Brooklyn--Battery Tunnel in the 2021 edition and none of it in the 2025 edition. At 16:30 on 10 April 2022, the same speed reports therefore raised an alert under the 2021 edition only (Fig.~\ref{fig:8}b, c).

The same limit holds for vessels. In 24 fragments of Automatic Identification System (AIS) reports from Honolulu Harbor in January 2017, a rule that required at least two fast vessels at three successive evaluations raised 303 alert episodes for a harbour zone and eight slightly shifted copies of it. Four retained evaluations verified every transition but dated no onset, eight dated 210 and the full history all 303. The fragments were chosen to show this mechanism and do not indicate how often it occurs. Online Resource 1 (S6.2) gives the selection, the rules and the steps to reproduce the replay.

\textbf{Answer.} Aggregation order and the timing of observations can change which alerts a monitor raises, and retained evidence decides which of its claims can be checked. A short window of complete keyed evaluations verifies every transition, and onsets require history back to the preceding break, in road and harbour replays alike. Where availability flags or map versions are missing, a verifier must either withhold answers or rely on assumptions, and the assumptions we tested missed real transitions and reported spurious ones.

\subsection{RQ5: What does native integration add over an exporter?}\label{sec:5.5}

\begin{figure}[!t]
\hypersetup{pdfview=Fit}
\centering
\includegraphics[width=\textwidth]{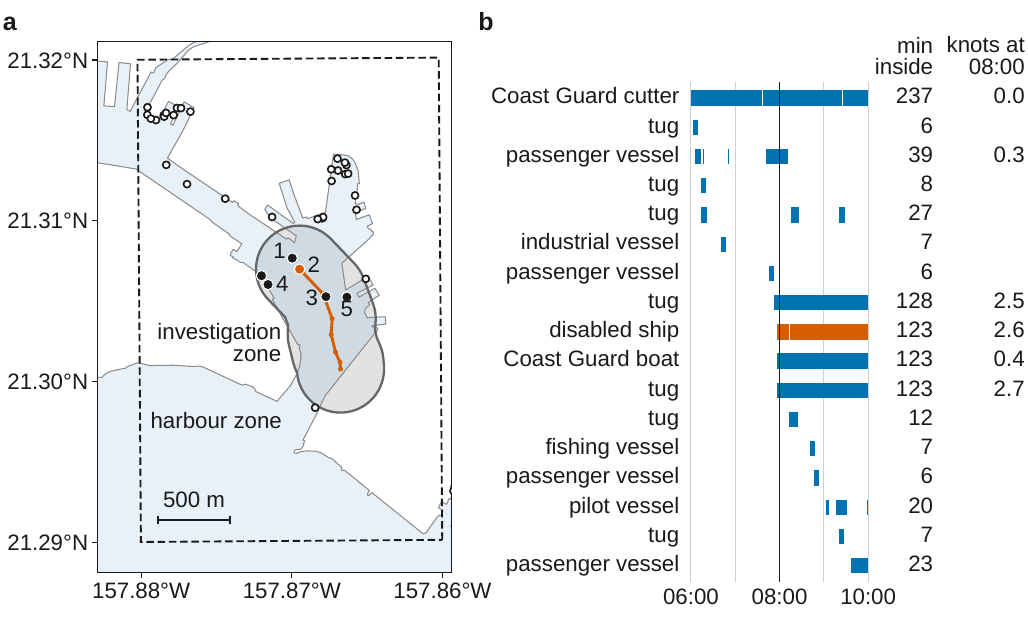}
\caption{The Honolulu Harbor replay on 13 January 2017 in Hawaii Standard Time. \textbf{a}~Vessels at 08:00. The dashed line bounds the harbour zone of the deployed rule. The investigation zone (shading) was drawn after the replay by buffering the track of the disabled ship (line with dots) by 300 m. Filled circles mark the six vessels inside it, of which the numbers 1 to 5 rank the five fastest, and open circles the other vessels. \textbf{b}~The 17 vessels that were inside the investigation zone between 06:00 and 10:00, in order of their first minute inside it during these hours. Bars show when each vessel was inside, and the columns give its minutes inside and, for the six vessels of \textbf{a}, its speed at 08:00 (vertical line). Gaps in a bar are minutes outside the zone or without a report in the preceding 300 s. Data from \citet{henriksen2023} and \citet{census2025}}\label{fig:9}
\end{figure}

We replayed one day of AIS reports in Honolulu Harbor around a documented incident (Fig.~\ref{fig:9}). On 13 January 2017 the container ship MATSON NAVIGATOR lost propulsion while leaving the harbour and was towed back to Pier 2, incident 2 in the HawaiiCoast\_GT dataset \citep{henriksen2023}. The replay covered the Hawaii Standard Time (HST) day with 58,645 reports from 115 vessels in 1,440 one-minute rounds, and each round used every vessel's latest report from the preceding 300 s. The deployed rule fired when at least two vessels moving at 5 knots (2.6 m/s) or more were inside the harbour zone at each of three successive rounds. We ran it natively and with two external designs that read the same PostGIS history through one table-driven exporter. X-zone exported the count for each zone. X-vessel exported each vessel's longitude, latitude and speed and its membership of every zone in the table. All three designs matched a separate reconstruction at all 1,440 rounds, with 28 firings and 28 resolutions each.

After the replay we drew an investigation zone from the ship's track: its seven reports from 07:58:56 until its speed fell below 0.5 knots at 08:19:56, buffered by 300 m into a polygon of 91 vertices and 0.746 km$^{2}$. Two questions followed. Q1 asked which vessels were inside the zone between 06:00 and 10:00 and for how many minutes. Q2 asked which five vessels inside it were fastest at 08:00 and where they were. Seventeen vessels accounted for 902 vessel-minutes (Fig.~\ref{fig:9}b), and the five fastest were two tugs, the disabled ship, a Coast Guard boat and a passenger vessel.

All three monitors kept running when we added the zone (Table~\ref{tab:8}). We reloaded the native catalogue and inserted one row in the exporter's table. For Q1, GeoPrometheus used the same expression to query the four retained hours and to record membership during the 240-minute replay with the zone in place. For Q2, the historical query and the recording rule shared the ranking expression. The rule recorded vessel identities and speeds. A geometry query retrieved the positions at the same instant. X-zone held counts without vessel identities and answered neither question. The first X-vessel scrape that included the new membership series began 58 ms after the database commit. X-vessel answered both questions from then on, but the monitor held no membership for the earlier four hours. The historical answers for the exporter designs came from Structured Query Language (SQL) queries over the PostGIS history or from X-vessel's exported coordinates, which a separate program and generated PromQL expressions tested against the polygon (Online Resource 1, S10). All of them matched the reference. To cover both periods, GeoPrometheus took four added lines for Q1 and seven for Q2, and X-vessel with the SQL history took 15 and 16, counting the shared zone insert once. These counts cover only queries and rules. They leave out client code, and for Q2 the rules of the two designs stored different results (Table~\ref{tab:8}), so they do not measure the total work.

\begin{table}[!t]
\centering
\caption{Post-hoc questions in the Honolulu Harbor replay}\label{tab:8}
\begin{tabularx}{\linewidth}{@{}>{\raggedright\arraybackslash}X>{\raggedright\arraybackslash}X>{\raggedright\arraybackslash}X>{\raggedleft\arraybackslash}p{1.7cm}>{\raggedleft\arraybackslash}p{1.7cm}@{}}
\toprule
\textbf{Route} & \textbf{Historical Q1 and Q2} & \textbf{Monitoring after the zone was added} & \textbf{Historical requests Q1~/~Q2\textsuperscript{a}} & \textbf{Added lines Q1~/~Q2\textsuperscript{b}} \\
\midrule
GeoPrometheus & Minute-by-minute membership and ranked positions & Both, with a position query for Q2 & 240 / 1 & 4 / 7 \\
\addlinespace[2.5pt]
X-zone & No vessel identities & Counts only & 1 / 1 & 2 / 2 \\
\addlinespace[2.5pt]
X-vessel & No prior zone flags\textsuperscript{c} & Both in PromQL & 1 / 1 & 4 / 9 \\
\addlinespace[2.5pt]
PostGIS & Both in SQL & No monitoring rule tested & 1 / 1 & 12 / 8 \\
\bottomrule
\end{tabularx}
\footnotetext{All three monitors continued running when the zone was added. Q1 covers 06:00--10:00 HST and Q2 08:00 HST. Online Resource 1 (S10) lists all routes.}
\footnotetext{\textsuperscript{a}~Request counts include probes that returned no data.}
\footnotetext{\textsuperscript{b}~Added lines count the zone insert, the queries or probes and the recording rules for each question, without client code. For Q1 the SQL query returned the minutes of each vessel, whereas a client summed them from the answers of GeoPrometheus and X-vessel. For Q2 the X-vessel rules also stored positions, which GeoPrometheus read with its query.}
\footnotetext{\textsuperscript{c}~The exported coordinates reproduced both historical answers in a separate program and in generated PromQL expressions.}
\end{table}

\textbf{Answer.} All three monitors raised identical alerts under the deployed rule. For a zone added later, GeoPrometheus used one spatial test for both the retained history and continued monitoring. For Q1, reading the four hours of history took 240 queries, one for each minute, and 2.8 s in total. After the replay with the zone in place they took 15.6 s, because the store had to search further back for some vessels' latest positions (Online Resource 1, S10). The exporter designs had recorded no membership for the history, because X-vessel recorded it only from the moment the zone was added and X-zone kept counts without vessel identities. X-vessel's coordinates could still supply it, through a separate program or a PromQL expression generated for this one zone.

\section{Discussion}\label{sec:6}

\subsection{Monitoring infrastructure as a capability of spatial informatics}\label{sec:6.1}

The system extends an operational monitor to geographic data and keeps the functions that made the monitor useful. A geographic application gains a scheduler, a numerical history, an alert state machine and a notification path. The monitor gains complete geometric observations, versioned reference layers, coverage-aware zeros and a compiler that composes spatial and numerical operations in both directions. The rule author chooses the order of aggregation and the records to keep, and Section~\ref{sec:3} shows how each choice bounds what can later be verified.

An external GIS with a well-designed exporter can retain the same information, and the method of Section~\ref{sec:3} applies to it unchanged. Separate totals decide only the threshold questions that Equation~\ref{eq:4} allows, a joint count repeats a fixed regional decision, and contributor identities support object-level persistence. Native integration changes where the spatial test runs. In the harbour replay, X-vessel kept identities and coordinates and answered for the new zone from the moment it was added, but it had recorded no membership for the hours before. PromQL can test the exported coordinates in both periods, with an expression generated from the edges of the polygon, about 24,000 characters for this one zone (Online Resource 1, S10). GeoPrometheus referred to the zone by name and applied one test to both periods. A zone defined during an investigation therefore applies to the monitor's own record of the past. The comparison concerns exporters. An alerting service that runs SQL on the spatial database itself, such as Grafana Alerting with PostGIS, could also use one predicate for both periods. It combines data from PostGIS and Prometheus through expressions on the query results \citep{grafana2026b}, whereas the rules of Section~\ref{sec:4.4} pass values from one to the other. Storing geometry in the monitor is also fast: GeoStore ingested positions and scans faster than TimescaleDB with PostGIS (Section~\ref{sec:5.2}).

\subsection{Implications for hazard and environmental monitoring}\label{sec:6.2}

Hazard warnings are often expressed in administrative units, because recipients recognise them \citep{lendholt2011}. Regional counts can show that a state was affected at every evaluation while leaving open whether the same station contributed throughout. The Delaware interval of Section~\ref{sec:5.4} is such a case, and the keyed record reveals it. Where a later reader may ask about individual stations, gauges or vessels, a rule should therefore record the keyed condition before it aggregates.

Hazard areas can also be redrawn. Smoke outlines, flood extents and exclusion zones change as better observations arrive, and an investigation may start from a boundary that did not exist during the event. In the harbour replay, the native monitor used the same test to decide whether past and incoming positions lay inside a zone drawn from the track of the disabled ship. The same would hold for any boundary tested against retained geometry, provided that the observations it needs were kept under their object keys.

Many Earth observation products describe one moment, arrive some time later and are then used for hours. Before deployment, an operator can check whether one observation covers all evaluations needed for the hold, including its final evaluation (Section~\ref{sec:5.4}). If it falls short, a second observation must arrive in time. The operator can then accept older evidence, shorten the hold or let the alert wait for a second image.

A satellite that did not pass and a satellite that saw no fire both leave a region without detections. A rule that treats the two cases alike can report a region as free of fire although no satellite observed it. The coverage declaration of Section~\ref{sec:3.3} keeps the two cases apart. Likewise, a mapped smoke polygon does not by itself show that smoke reached the ground \citep{liu2024}.

\subsection{Towards GeoAIOps}\label{sec:6.3}

Geospatial observability is the substrate on which GeoAIOps can be built (Fig.~\ref{fig:1}), just as metrics, rules and alert records underpin AIOps. A notification identifies a decision worth investigating. An investigator, human or automated, can follow the alert identity to the executed evaluation times, read the keyed series for the affected unit, query the selected geometries and coverage at those instants and check the catalogue version before interpreting any difference. Each step answers a different question. A receipt establishes delivery, a transition establishes a change in rule state, and the observations determine which explanations the evidence permits.

To show how an agent can use this evidence, we gave a local language model (Qwen3.8, 27 billion parameters, temperature 0) two read-only tools. The model queried a copy of the native store from the harbour replay in Section~\ref{sec:5.5}. One tool listed the metrics, labels and zones. The other ran an instant GeoPromQL query at a chosen minute. Three point-in-time questions asked which five vessels inside the zone had the highest speed at 08:00 and where they were, which vessels were inside it at 08:15, and which were moving at 1 knot or faster at 08:09 and how fast. The first repeats Q2 of Section~\ref{sec:5.5}. The prompt named the investigation zone. In every session the model consulted the catalogue for the schema, wrote its own queries and cited the calls behind each vessel in its answer. All nine sessions, three per question, matched separate calculations from the same reports, and all 21 cited calls returned identical results when rerun against a fresh copy of the store (Online Resource 1, S11). The three sessions on the 08:00 question used all 12 permitted calls and answered after one reminder. The prompts were settled in exploratory runs, so the demonstration shows how monitoring evidence reaches an agent and how its use can be checked. It is not a measurement of model accuracy, and having an agent verify a transition or date an onset is left to later work.

Equation~\ref{eq:8} also gives autonomous investigation a principle of evaluation. If two admissible histories remain consistent with the evidence an agent has gathered and imply different answers, the agent should seek a distinguishing observation or report the ambiguity rather than choose. A companion study will build on this foundation to develop agents that select queries across time, test competing hypotheses and attribute root causes in geographic incidents, using standard tool protocols and curated domain knowledge.

\subsection{Scope and future work}\label{sec:6.4}

The evaluation used replayed and synthetic workloads on one host. The smoke replay covers one month and 48 sites, and the external comparison covers one day, one harbour zone and 115 vessels. The case studies show that the system evaluates a stated rule correctly, not that the rule is the right one for its domain. For operational use, thresholds, hold times and reference layers should be chosen with domain experts. Mixed expressions evaluate at one instant, so a history of spatial results is either recorded in advance by a rule or read with one query per evaluation time. A spatial predicate establishes the relation it states. Attributing an observed change to a physical cause, such as transported smoke rather than local emissions, requires domain models beyond the monitor \citep{childs2022}. GeoPrometheus is a fork of Prometheus v3.16.0 that changes only five existing non-test Go files. Merging it with v3.17.0 left one small conflict, after which the spatial tests passed (Online Resource 1, S1).

Three extensions follow. The first is automatic archiving, which would store the evaluation times, reference version and delivery records of each alert without extra rules or programs (Section~\ref{sec:4.6}). The second is scale, with GeoStore partitions distributed across nodes and rule groups divided by geography. The third is a set of predicates that interpolate between observations.

\section{Conclusions}\label{sec:7}

Operational monitoring and spatial informatics have largely developed separately. One excels at evaluating rules continuously and tracking every alert, the other at representing and relating geographic phenomena. We joined them in one system. By controlling where a query enters and returning spatial results to the native engine as virtual series, it lets one rule combine time-series, geometry and reference stores in both directions. In our synchronous write tests, GeoStore acknowledged positions and scans at 2.7 and 4.3 times the rates of TimescaleDB with PostGIS. Spatial indexes reduced P99 latency by a factor of up to 68.8 for selective queries. Grouped spatial rules kept 500 alerts on a five-second clock. In a month of wildfire smoke over 48 air-quality sites, one 67-rule group reproduced every expected alert.

The model of geospatial observability explains what such a system must retain. What a monitor can later establish depends on where spatial aggregation happens and which evidence is kept. The key that leaves a spatial operation determines what the monitor can follow. In the smoke replay, a single image could sustain an alert only when its usable lifetime exceeded the hold. A short window of complete evaluations verifies every transition but dates the onset of an episode, the evaluation at which its alert began firing, only when it reaches back to a known state. In the harbour replay, all three monitors raised the same alerts. For a zone defined after deployment, one native expression covered the retained history and continued monitoring, whereas an exporter that kept vessel identities supplied membership only from then on. In a first demonstration, a local language-model agent gathered evidence about the harbour zone through read-only queries, and every call it cited returned the same result when rerun. Together these results give spatial informatics an operational foundation on which GeoAIOps can be built.

\backmatter
\makeatletter
\def\toclevel@subparagraph{1}
\makeatother

\bmhead{Supplementary information}

\textbf{Online Resource 1} (PDF) Implementation scope, experiment protocols, rules and expressions, and additional results (Sections S1--S11)

\bmhead{Abbreviations}

AI: artificial intelligence; AIOps: artificial intelligence for IT operations; AIS: Automatic Identification System; API: application programming interface; AST: abstract syntax tree; CPU: central processing unit; EPSG: European Petroleum Survey Group (geodetic parameter registry); GeoAIOps: geospatial artificial intelligence for operations; GeoPromQL: PromQL extended with spatial and table functions; GIS: geographic information system; GIScience: geographic information science; HMS: Hazard Mapping System; HST: Hawaii Standard Time; IT: information technology; LSN: log sequence number; OSS: open-source software; P99: 99th percentile; PM$_{2.5}$: fine particulate matter; PromQL: Prometheus Query Language; RQ: research question; SQL: Structured Query Language; TIGER: Topologically Integrated Geographic Encoding and Referencing; UTC: Coordinated Universal Time; VIIRS: Visible Infrared Imaging Radiometer Suite; WGS 84: World Geodetic System 1984

\section*{Statements and Declarations}
\addcontentsline{toc}{section}{Statements and Declarations}
\makeatletter
\def\toclevel@subparagraph{2}
\makeatother

\bmhead{Funding}
No funding was received for conducting this study.

\bmhead{Competing interests}
The authors have no relevant financial or non-financial interests to disclose.

\bmhead{Ethics approval and consent to participate}
Not applicable. The study did not involve human participants or animals.

\bmhead{Consent for publication}
Not applicable.

\bmhead{Data availability}
The input data are public and cited in the reference list. The environmental replay used hourly fine particulate readings \citep{epa2026}, smoke polygons \citep{noaa2023}, satellite fire detections for Canada \citep{nasa2025} and boundaries \citep{census2025,naturalearth2022}. The district replay used traffic speed reports \citep{nycdot2026} and the 2021 and 2025 TIGER/Line districts \citep{census2025}. The harbour replays used AIS reports from HawaiiCoast\_GT v1.0 \citep{henriksen2023} under CC BY 4.0. The base maps of the figures come from \citet{naturalearth2022}, the \citet{nycdcp2026} and the \citet{census2025}. The data of the US federal agencies are public-domain works of the US Government, Natural Earth data are in the public domain, and the New York City data are used under the NYC.gov terms of use for open data. The storage benchmarks and geometric checks used generated data. The programs, settings and results of the write comparisons in Section~\ref{sec:5.2} are available in the Zenodo repository at \href{https://doi.org/10.5281/zenodo.25617242}{https://doi.org/10.5281/zenodo.25617242} \citep{liu2026}. Other derived data, rule files and the replay, benchmark and verification programs are available from the corresponding authors upon reasonable request. Online Resource 1 describes the protocol of each experiment and gives the main rules and expressions.

\bmhead{Materials availability}
Not applicable.

\bmhead{Code availability}
The source code of GeoPrometheus is available at \href{https://github.com/LiuPacific/prometheus/tree/geoprometheus-v1.0.0}{https://github.com/LiuPacific/prometheus} under the Apache License 2.0. The write comparisons with other systems used GeoPrometheus at tag geoprometheus-v1.1.0 (commit 1872\allowbreak{}20ad\allowbreak{}4cfe\allowbreak{}cf5a\allowbreak{}8106\allowbreak{}42b4\allowbreak{}a7f5\allowbreak{}3520\allowbreak{}d5b4\allowbreak{}728d), and the other experiments used tag geoprometheus-v1.0.0 (commit 89e8\allowbreak{}11fb\allowbreak{}42b3\allowbreak{}37c4\allowbreak{}75ca\allowbreak{}8ca6\allowbreak{}53ee\allowbreak{}f465\allowbreak{}440c\allowbreak{}88d2). The tests of process loss used both. The later tag changes only the default limits of the write receiver. The server is written in Go and was built with Go 1.26.7, SQLite and SpatiaLite. Prometheus and PromQL are registered trademarks of The Linux Foundation. The spatial extensions described here are the authors' research implementation.

\bmhead{Author contributions}
\textbf{Taiping Liu:} Conceptualization, Methodology, Software, Formal analysis, Investigation, Writing -- original draft, Writing -- review \& editing. \textbf{Kangyu Liang:} Data curation. \textbf{Yifei Wang:} Resources. \textbf{Guiping Hu:} Conceptualization. \textbf{Ziheng Sun:} Methodology. \textbf{Lizhi Wang:} Conceptualization, Supervision.

\bmhead{AI Use Declaration}
OpenAI Codex and Anthropic Claude assisted in software implementation, experiment execution, and manuscript refinement. The authors developed the research concept, overall system architecture, individual module designs, compatibility mechanisms, experimental designs, and performance optimisation strategies. The AI tools assisted in implementing the technical details based on these designs. For the manuscript, the authors established the overall structure and drafted individual sections, while the AI tools assisted in integrating these sections, improving coherence, and refining the language. The original draft was written in Markdown, and the AI tools converted it to the LaTeX format for submission. The authors reviewed the resulting code and manuscript, and separate scripts were used to verify the reported experimental results. The authors take full responsibility for the content of this article.

\bibliography{references}

\end{document}